\pdfoutput=1
\documentclass[conference]{ernie}
\usepackage{ernie-kit}

\title{Gated Delta Hyper-Connections: Separating Residual Mixing from State Retention}
\ERNIEsetup{
  partner-logos={%
    \includegraphics[height=23.6pt,alt={HKUST (Guangzhou)}]{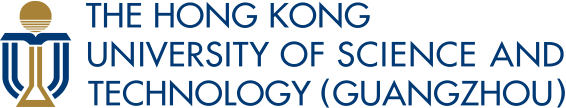}\hspace{13pt}%
    \begin{pgfpicture}
      \pgfpathcircle{\pgfpointorigin}{15pt}
      \pgfusepath{clip}
      \pgftext{\includegraphics[height=38pt]{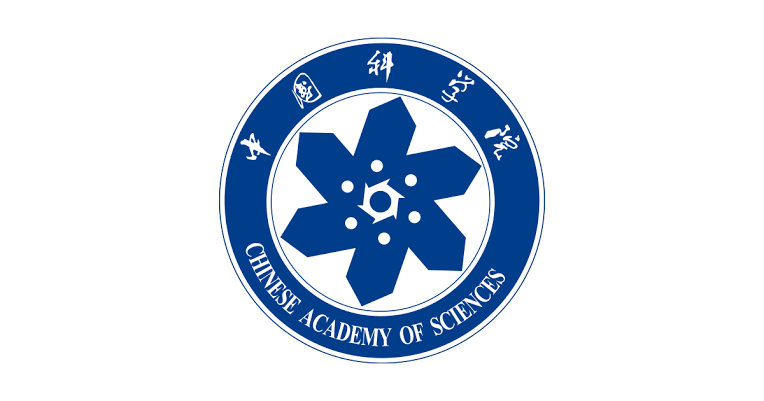}}
    \end{pgfpicture}},
  date={December 2026},
  publication={ICLR 2027},
  subject={Multi-stream residual architectures for Transformers},
  keywords={GDHC, hyper-connections, Transformers, state retention}
}
\ERNIEaffiliation{ERNIE Team, Baidu}
\ERNIEaffiliation{The Hong Kong University of Science and Technology (Guangzhou)}
\ERNIEaffiliation{Institute of Computing Technology, Chinese Academy of Sciences}
\ERNIEauthor[lead=shangjunyuan@baidu.com]{Junyuan Shang}{1,2}
\ERNIEauthor[intern]{Zhuangfei Hu}{2}
\ERNIEauthor[intern]{Yehan Yang}{1,3}
\ERNIEauthor{Yinqi Yang}{1}
\ERNIEauthor{Shuohuan Wang}{1}
\ERNIEauthor{Dianhai Yu}{1}
\ERNIEauthor[corresponding=yongqizhang@hkust-gz.edu.cn]{Yongqi Zhang}{2}

\newcommand{\GDHCi}{\mbox{GDHC\textsubscript{iHC}}}
\newcommand{\GDHCm}{\mbox{GDHC\textsubscript{mHC}}}

\begin{document}
\begin{titlepanel}
\maketitle

\begin{abstract}
Hyper-Connections (HC) expand Transformer residual pathways into multiple streams, offering a scaling dimension beyond model depth and width. Manifold-Constrained Hyper-Connections (mHC) stabilize cross-stream mixing, but mixing alone does not control how much of the carried state is retained: under exact doubly stochastic mixing, the stream-average component is left unattenuated as layers add new outputs. Our measurements on trained models show that this component grows faster across depth than the remaining state, while write gates become more concentrated and lose mass during training. These observations motivate \textbf{Gated Delta Hyper-Connections (GDHC)}, which adds explicit retention control alongside the existing read/write maps by combining global decay with write-aligned erasure. Decay regulates overall retention, while erasure selectively attenuates old content along the incoming write direction, independently of write strength. Experiments with mHC and identity-mixer iHC show lower training and held-out loss in both a $4$B-parameter and a $7$B-parameter mixture-of-experts model ($0.55$B and $0.91$B active parameters). On the larger model, ten-task means rise by $0.86$--$1.30$ points on iHC and $0.13$--$0.25$ on mHC. On the smaller model, the combined configuration has lower training perplexity than either control alone. GDHC also flattens activation profiles and increases median write-gate mass; the common-mode profile turns from accumulation into a decline in the larger mHC model and becomes nearly flat in its iHC counterpart. Together, these results support explicit retention as a complementary control in multi-stream residual architectures.
\end{abstract}
\end{titlepanel}

\section{Introduction}
Residual connections~\citep{he2016deep} make deep networks trainable through a simple operation: carry the current representation forward and add the next layer's output. In Transformers, this lets attention and MLP blocks build on earlier computations across depth. Beyond increasing model depth or width, recent work explores the residual pathway itself as a scaling dimension~\citep{pagliardini2024denseformer,menghani2025laurel}. Hyper-Connections (HC)~\citep{zhu2025hyper} expand this pathway into multiple streams, with learned maps that read, mix, and write their contents without widening the attention or MLP blocks. Stable propagation through repeated mixing is essential to this design. Manifold-Constrained Hyper-Connections (mHC)~\citep{xie2025mhc} address it by constraining the mixer to limit amplification across depth. Expanded residual pathways have also reached industrial-scale language models, including DeepSeek-V4~\citep{deepseek2026v4}, Qwen3.8-Next~\citep{qwen2026next}, GLM-5.3-Flash~\citep{zai2026glm53flash}, and Hy4~\citep{tencent2026hy4}.

Stable mixing leaves a second question open: \emph{how much old state should remain when each layer adds new content?} An exactly doubly stochastic mixer preserves the average across residual streams, even though it can contract differences between them. Contributions to this stream-average component therefore pass through subsequent mixers without attenuation. Removing such content requires later layers to write an offsetting contribution through the same pathway used to introduce new information, coupling removal of old state with addition of new state. Thus, as in an ordinary additive residual connection, the carried state has no independent retention control separate from mixing and writing. This motivates extending the residual update with an explicit retention mechanism (Section~\ref{sec:method}).

Measurements in trained models make this question concrete. In $18$- and $30$-layer mHC models, layer-input absolute maxima grow by factors of $6.1$ and $13.8$ across depth; direct state decomposition in the larger model locates faster relative growth in the stream-average component (Figure~\ref{fig:carrier}). Meanwhile, read-gate allocation broadens during training, whereas write gates become more concentrated and lose total weight (Figure~\ref{fig:gate}). Activation scale also affects the balance between retained state and new content: a fixed-size write makes a smaller relative change to a larger state. These observations motivate controlling the old state directly while allowing each layer to choose its new write independently.

\textbf{Gated Delta Hyper-Connections (GDHC)} provides this control through two complementary operations. An input-dependent scalar \textbf{decay} regulates overall retention, including the component preserved by mixing. Rank-one \textbf{erasure} then permits additional attenuation along the stream-space direction selected by the incoming write. Combining the two allows gentle global decay and stronger revision in the selected direction, while orthogonal components receive only the global factor. Erase strength is learned independently of write strength, separating how much to remove from how much to add. Building on gated delta updates~\citep{yang2025gdn,hatamizadeh2026gdn2} and depth-wise rewriting~\citep{zhang2026ddl}, GDHC integrates these controls with the existing mixer and read/write maps. The same construction applies to both mHC and identity-mixer iHC~\citep{tencent2026hy4}.

Our main experiments compare GDHC with mHC and iHC at two scales. On A1B ($7$B parameters, $0.91$B active), the observed ten-task gains are $0.86$--$1.30$ points on iHC and $0.13$--$0.25$ points on mHC across the two budgets. On A500M ($4$B parameters, $0.55$B active), the combined configuration has lower training perplexity than either control alone on both bases. On A700M, the iHC gain in held-out loss holds in each of three independent seeds, and a fixed common-mode erase key is worse than the write-tied key in four of five seeds. The internal state changes consistently with the proposed retention mechanism: on A1B mHC, the deep-to-shallow activation-maximum ratio falls from $13.8$ to $1.5$, and the common-mode profile turns from accumulation into a decline, alongside a larger median relative net state change. Section~\ref{sec:exp} connects these performance and diagnostic results to the two retention controls.

This work makes three contributions.
\begin{contributions}
\item We distinguish \textbf{state retention from cross-stream mixing} in multi-stream residual pathways, and show that mHC's preserved stream-average component accumulates disproportionately with depth.
\item We build GDHC by combining \textbf{global decay and write-aligned erasure} within the existing multi-stream interface, and give a norm bound for the carried-state operator conditioned on the realized gates.
\item Experiments on mHC and iHC show \textbf{lower training and held-out loss and higher observed A1B task means}, while diagnostics show reduced depth-wise accumulation alongside substantial local state revision.
\end{contributions}

\section{Preliminaries}
\label{sec:prelim}

Each multi-stream residual update combines a carried-state transition with a new branch write. Separating these terms lets us distinguish how the base mixer propagates existing state from how successive writes accumulate new content across depth.

\paragraph{Multi-stream residual updates.}
Let $L$ be the number of Transformer layers, $C$ the hidden size, and $n$ the number of residual streams. Attention and MLP sub-layers are indexed by $l=1,\ldots,2L$. Suppressing batch and token indices, the state is $\mathbf{x}_l\in\mathbb{R}^{n\times C}$, with one $C$-dimensional stream per row. Across these streams, a read map $\mathbf{H}^{\mathrm{pre}}_l\in\mathbb{R}^{1\times n}$ forms the branch input, a write map $\mathbf{H}^{\mathrm{post}}_l\in\mathbb{R}^{1\times n}$ distributes its output, and a mixer $\mathbf{B}_l\equiv\mathbf{H}^{\mathrm{res}\top}_l$ propagates the old state:
\begin{equation}
\begin{aligned}
    \mathbf{o}_l&=\mathbf{H}^{\mathrm{pre}}_l\mathbf{x}_l,
    &\mathbf{v}_l&=F_l\!\left(\mathrm{LN}(\mathbf{o}_l)\right),\\
    \mathbf{x}_{l+1}&=\underbrace{\mathbf{B}_l\mathbf{x}_l}_{\text{carried state}}
    +\underbrace{\mathbf{H}^{\mathrm{post}\top}_l\mathbf{v}_l}_{\text{new write}}.
\end{aligned}
\label{eq:hc}
\end{equation}
Here $F_l$ is attention or an MLP, and $\mathrm{LN}$ is the branch's pre-normalization. The maps depend on the current token's state; attention still operates over tokens even though the token index is omitted. Importantly, pre-normalization acts only on the branch input and does not directly control the scale of the carried-state term $\mathbf{B}_l\mathbf{x}_l$.

\paragraph{Base mixers.}
HC learns an unconstrained mixer. mHC~\citep{xie2025mhc} uses
\begin{equation}
    \mathbf{H}^{\mathrm{pre}}_l=\sigma(\mathbf{u}^{\mathrm{pre}}_l),\qquad
    \mathbf{H}^{\mathrm{post}}_l=2\sigma(\mathbf{u}^{\mathrm{post}}_l),\qquad
    \mathbf{B}_l=\mathrm{SK}(\mathbf{u}^{\mathrm{res}}_l)^\top,
\label{eq:mhc}
\end{equation}
where unconstrained logits $\mathbf{u}^{\mathrm{pre}}_l,\mathbf{u}^{\mathrm{post}}_l\in\mathbb{R}^{1\times n}$ and $\mathbf{u}^{\mathrm{res}}_l\in\mathbb{R}^{n\times n}$ are produced by a linear mapping head from the current token's normalized residual features. Here $\sigma$ is the elementwise sigmoid and $\mathrm{SK}$ denotes Sinkhorn normalization toward a doubly stochastic matrix. iHC instead fixes $\mathbf{B}_l=\mathbf{I}$ while retaining learned read/write maps~\citep{tencent2026hy4}. We refer to this existing choice of  $\mathbf{B}_l$ as the \emph{base mixer}. Later, GDHC augments the carried-state path with explicit retention controls, yielding an \emph{effective transition} ($\mathbf{M}_l$) distinct from the base mixer.

\paragraph{What constrained mixing preserves.}
To assess retention under constrained mixing, consider the average across streams. An exact nonnegative doubly stochastic base satisfies $\mathbf{B}_l\mathbf{1}=\mathbf{1}$ and $\mathbf{1}^\top\mathbf{B}_l=\mathbf{1}^\top$, preserving both the stream average $\bar{\mathbf{x}}_l=\mathbf{1}^\top\mathbf{x}_l/n$ and its replicated component $\mathbf{1}\bar{\mathbf{x}}_l$, called the \emph{common mode}. Averaging Equation~\ref{eq:hc} gives
\begin{equation}
    \bar{\mathbf{x}}_{l+1}
    =\bar{\mathbf{x}}_l+
      \frac{s(\mathbf{H}^{\mathrm{post}}_l)}{n}\,\mathbf{v}_l,
\label{eq:mean_recur}
\end{equation}
where $s(\mathbf{h})=\sum_jh_j$ is the gate's total weight. Each branch therefore writes onto a component whose previous value is \textbf{carried forward with coefficient one}. Later writes may reinforce or cancel earlier content, but the mixer provides no independent attenuation of this component. Hence, although $\lVert\mathbf{B}_l\rVert_2=1$ limits amplification by the mixer itself, it does not bound the full state after repeated writes. mHC can contract the zero-mean subspace while preserving the common mode, whereas the identity base preserves every direction. Appendix~\ref{app:carrier} extends this analysis to approximate Sinkhorn bases. Whether this preserved state actually accumulates in trained models is the empirical question addressed next.

\section{Activation Growth and Gate Adaptation}
\label{sec:obs}

Preservation identifies what mixing leaves unchanged, but not whether the preserved state actually accumulates after repeated writes. We therefore examine depth-wise state growth and track how the learned read/write interface adapts during training.

Diagnostics use four-stream A500M and A1B models, with depth snapshots taken at step $50.00$K. Common-mode decomposition is reported for A1B on both mHC and iHC; detailed probe definitions and aggregation are given in Appendix~\ref{app:impl}.

\subsection{Activation growth is strongest in the preserved component}
\label{sec:obs:carrier}

\begin{figure}[htbp]
\centering
\includegraphics[width=0.95\textwidth]{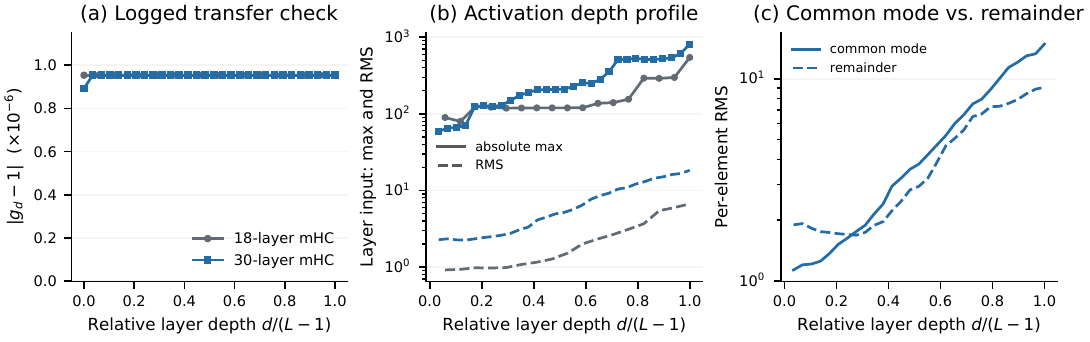}
\caption{\textbf{Activation growth is strongest in the component preserved by mixing.} (a) The logged transfer statistic remains near one. (b) Maxima and RMS increase across depth. (c) Common-mode RMS grows faster than the RMS of the remainder. Grey denotes A500M and blue denotes A1B. Both curves in (c) are blue because this comparison uses only A1B. State profiles omit the embedding-facing layer and use $d=1,\ldots,L-1$. Panel (a) is an implementation diagnostic (Appendix~\ref{app:impl}).}
\label{fig:carrier}
\end{figure}

Layer-input maxima rise from $89.5$ to $544$ in A500M and from $59$ to $812$ in A1B (Figure~\ref{fig:carrier}(b)). Defining $R=A_{L-1}/A_1$, where $A_d$ is the absolute maximum at layer $d$, gives depth ratios of $6.1$ and $13.8$. RMS grows by $7.3\times$ and $8.1\times$, respectively, showing that the growth is not confined to isolated activation outliers. The logged transfer statistic stays within $10^{-6}$ of one (panel (a)); that axis is the one the projection normalizes, so the panel confirms the implementation rather than a property of the learned base (Appendix~\ref{app:impl}).

\paragraph{Which component grows.}
Overall scale does not reveal where the growth occurs. We decompose $\mathbf{x}_l=\mathbf{1}\bar{\mathbf{x}}_l+\mathbf{x}_l^\perp$ into the common mode and the zero-mean remainder, and measure their per-element RMS separately (Figure~\ref{fig:carrier}(c)). On A1B, the common-mode depth ratio exceeds that of the remainder by a factor of $1.59$ on iHC and $2.73$ on mHC (Table~\ref{tab:commonmode}). Its energy share rises from $0.413$ to $0.636$ on iHC and from $0.264$ to $0.721$ on mHC. The growth is therefore disproportionately concentrated in the component preserved by mixing.

\subsection{Write gates become more concentrated during training}
\label{sec:obs:gate}

Beyond state scale at a fixed checkpoint, the read/write maps reveal how the interface adapts during training. For a positive gate $\mathbf{h}\in\mathbb{R}_{+}^{n}$, mass $s(\mathbf{h})$ measures total gate weight, while its \emph{effective width} measures how that weight is distributed:
\begin{equation}
    n_{\mathrm{eff}}(\mathbf{h})=
    \frac{\bigl(\sum_jh_j\bigr)^2}{\sum_jh_j^2}\in[1,n].
\label{eq:neff}
\end{equation}
Width ranges from concentration on one stream ($1$) to equal allocation ($n$). Reported values are the effective width of the token-averaged gate.\footnote{Each logged per-stream value is a mean over the tokens of a microbatch, over monitored microbatches, and over devices. Later mentions shorten this to gate width.} These statistics describe gate allocation; the resulting branch write also depends on $\mathbf{v}_l$.

\begin{figure}[htbp]
\centering
\includegraphics[width=0.85\textwidth]{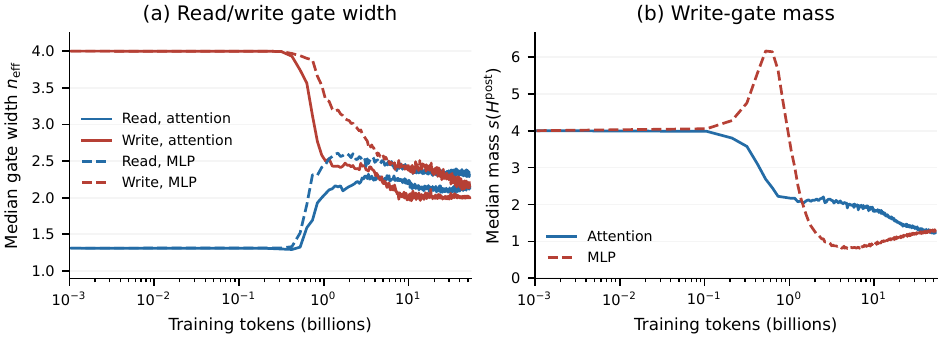}
\caption{\textbf{Read gates broaden as write gates concentrate.} A1B mHC attention and MLP branches: (a) effective widths of the token-averaged gates, defined in Equation~\ref{eq:neff}, and (b) write-gate mass. Curves show medians over layers $1$--$28$; aggregation is specified in Appendix~\ref{app:impl}.}
\label{fig:gate}
\end{figure}

During A1B training, median attention read width increases from its configured initial value of $1.31$ to $2.13$, while write width falls from $4.00$ to $2.00$ and write-gate mass from $4.00$ to $1.24$ (Figure~\ref{fig:gate}). A500M follows the same pattern, reaching widths of $2.04$ for reading and $1.54$ for writing, with write mass $0.89$; MLP branches behave similarly. Thus, as training progresses, reads become more distributed across streams while writes become more selective and carry less total gate weight.\footnote{A released DeepSeek-V4-Flash~\citep{deepseek2026v4} checkpoint shows a qualitatively similar allocation pattern, with broad reads and some highly concentrated writes (Appendix~\ref{app:flow}).}

Across depth, the trend is different from the decline over training: at step $50.00$K, deeper layers have larger write-gate mass. Its depth correlation ranges from $r=+0.88$ to $+0.97$ across models and branches.

\paragraph{Implications for residual updates.}
These observations motivate controlling carried state separately from the new write. A single erase direction aligned with a concentrated write can remove only a fraction of the energy of a pure common-mode input (Appendix~\ref{app:carrier}). Global decay acts on all streams, while erasure lets the branch further attenuate the component it is about to update. Independent erase and write strengths further separate how much old content to remove from how much new content to add.

\section{Gated Delta Hyper-Connections}
\label{sec:method}

GDHC inserts explicit retention control into the carried-state path after base mixing and before the new branch write, while leaving the existing read/write interface unchanged.

\subsection{The residual update with retention control}
\label{sec:method:design}

\begin{figure}[htbp]
\centering
\includegraphics[width=\textwidth]{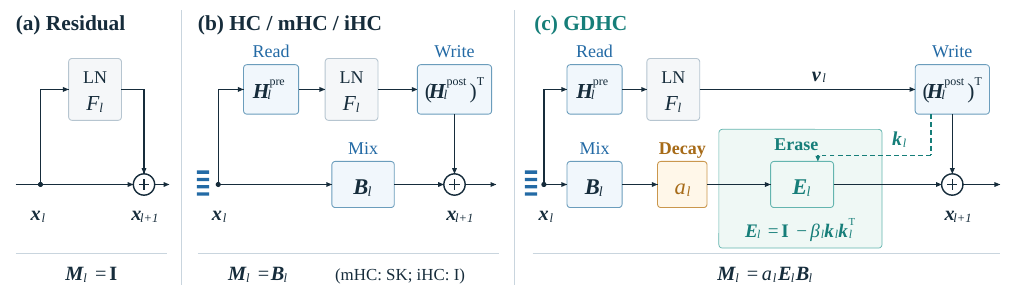}
\caption{\textbf{Retention control enters the carried-state path.} Carried-state operators for (a) an ordinary residual connection, (b) hyper-connections with a base mixer, and (c) GDHC, which composes that mixer with global decay $a_l$ and erasure $\mathbf{E}_l$ along the write direction $\mathbf{k}_l$. The read and write maps have the same form in (b) and (c). The branch reads the unmodified state, and $a_l=1$ at sub-layers that carry no decay head.}
\label{fig:method}
\end{figure}

For the mHC or iHC base $\mathbf{B}_l$, let $a_l\in(0,1]$ control global retention, $\beta_l\in[0,1]$ control erasure, and $\mathbf{k}_l\in\mathbb{R}^{n}$ be a unit vector derived from the write map. GDHC defines the effective carried-state transition as:
\begin{gather}
    \boxed{\mathbf{M}_l=a_l\mathbf{E}_l\mathbf{B}_l,
    \qquad\mathbf{E}_l=\mathbf{I}-\beta_l\mathbf{k}_l\mathbf{k}_l^\top}
    \label{eq:gdhc_transition}\\
    \mathbf{x}_{l+1}=\mathbf{M}_l\mathbf{x}_l
    +\mathbf{H}^{\mathrm{post}\top}_l\mathbf{v}_l.
\label{eq:recur}
\end{gather}
Writing $\mathbf{y}_l=\mathbf{B}_l\mathbf{x}_l$ separates the update into three terms:
\begin{equation}
    \mathbf{x}_{l+1}
    =\underbrace{a_l\mathbf{y}_l}_{\text{global retention}}
    -\underbrace{a_l\beta_l\mathbf{k}_l(\mathbf{k}_l^\top\mathbf{y}_l)}_{\text{directional erasure}}
    +\underbrace{\mathbf{H}^{\mathrm{post}\top}_l\mathbf{v}_l}_{\text{new write}}.
\label{eq:gdhc_expanded}
\end{equation}
For fixed base maps, $a_l=1$ and $\beta_l=0$ recover the base update in Equation~\ref{eq:hc}; Figure~\ref{fig:method} illustrates where the two retention controls enter the residual path.

\subsection{Global decay regulates overall retention}
\label{sec:method:decay}

In Equation~\ref{eq:mean_recur}, the stream average persists with coefficient one. Global decay makes that coefficient controllable: under decay alone, a common-mode input $\mathbf{1}\mathbf{q}^\top$ is scaled to $a_l\mathbf{1}\mathbf{q}^\top$ before the new write is added. For the global-RMS form of the gate input (see Appendix~\ref{app:impl} for the per-stream form), define $\tilde{\mathbf{x}}_l=\mathrm{vec}(\mathbf{x}_l)\in\mathbb{R}^{nC}$ and $r_l=1/(\mathrm{RMS}(\tilde{\mathbf{x}}_l)+\varepsilon)$, with $\varepsilon=10^{-6}$. A scalar head gives
\begin{equation}
    a_l=\sigma\!\left(\alpha^{\mathrm{dec}}_l r_l
    \boldsymbol{\theta}^{\mathrm{dec}\top}_l\tilde{\mathbf{x}}_l+b^{\mathrm{dec}}_l\right),
    \qquad\boldsymbol{\theta}^{\mathrm{dec}}_l\in\mathbb{R}^{nC}.
\label{eq:decay}
\end{equation}
Each decay head has its own projection, scale, and bias. Initialization keeps retention close to the base update: zero projections, scales of $0.01$, and biases of $6$ give $a_l\approx0.9975$. Appendix~\ref{app:impl} details normalization and optimization.

\subsection{Write-aligned erasure enables selective revision}
\label{sec:method:erase}

Each branch writes new content along a single direction in stream space. GDHC aligns erasure with this direction, allowing stronger revision where new content is introduced while leaving orthogonal components subject only to global decay. Define
\begin{equation}
    \mathbf{k}_l=\frac{\mathbf{H}^{\mathrm{post}\top}_l}{\lVert\mathbf{H}^{\mathrm{post}}_l\rVert_2},
    \qquad
    w_l=\lVert\mathbf{H}^{\mathrm{post}}_l\rVert_2.
\label{eq:write_key}
\end{equation}
Writing the new contribution as $w_l\mathbf{k}_l\mathbf{v}_l$ and projecting the update onto $\mathbf{k}_l$ yields
\begin{equation}
    \mathbf{k}_l^\top\mathbf{x}_{l+1}
    =a_l(1-\beta_l)\mathbf{k}_l^\top\mathbf{B}_l\mathbf{x}_l+w_l\mathbf{v}_l.
\label{eq:key_recur}
\end{equation}
Along $\mathbf{k}_l$, \emph{old-state retention} is controlled by $a_l(1-\beta_l)$, while the \emph{new write} is controlled independently by $w_l$. In orthogonal directions, the mixed state is affected only by $a_l$. Reusing the write direction provides a data-dependent erase key without introducing additional key parameters.

Erase strength is predicted independently of the write magnitude:
\begin{equation}
    \beta_l=\beta_{\max}\sigma\!\left(\alpha^{\mathrm{er}}_l r_l
    \boldsymbol{\theta}^{\mathrm{er}\top}_l\tilde{\mathbf{x}}_l+b^{\mathrm{er}}_l\right).
\label{eq:erase}
\end{equation}
As with decay, each sub-layer has its own projection, scale, and bias. We use $\beta_{\max}=1$, so erasure attenuates the selected component without reversing its sign. Zero projections, scales of $0.01$, and bias $b^{\mathrm{er}}_l=-6$ initialize erasure near zero, keeping GDHC close to the base update. Appendix~\ref{app:neg} considers $\beta_{\max}=2$.

\subsection{Operator bound and practical choices}
\label{sec:method:stride}

Erasure can introduce negative off-diagonal entries, taking the effective transition outside the doubly stochastic set. Its norm therefore needs a separate bound. Conditioned on realized gates, $\mathbf{E}_l$ has eigenvalue $1-\beta_l$ along $\mathbf{k}_l$ and $1$ in the orthogonal complement, so $\lVert\mathbf{E}_l\rVert_2=1$ for $n>1$ and $\beta_l\in[0,1]$. With an exact doubly stochastic or identity base,
\begin{equation}
    \lVert\mathbf{M}_l\rVert_2\leq a_l\lVert\mathbf{B}_l\rVert_2\leq a_l.
\label{eq:operator_bound}
\end{equation}
Hence the carried-state transition is non-expansive, and becomes contractive when $a_l<1$. Equation~\ref{eq:operator_bound} bounds the carried-state path with realized gates, not the full nonlinear block Jacobian or state magnitude after new writes. Appendix~\ref{app:carrier} treats finite Sinkhorn normalization.

\paragraph{Decay placement.}
Across successive carried-state transitions, scalar factors multiply, making decay frequency as important as each gate's value. Over $36$ sub-layers, constant factors of $0.9975$ and $0.95$ yield products of approximately $0.914$ and $0.158$. GDHC therefore controls this frequency with stride $s$: a decay head is active when $(l-1)\bmod s=0$, with $a_l=1$ elsewhere. Erasure remains available at every sub-layer. Experiments compare dense decay ($s=1$) with the default $s=5$.

\section{Experiments}
\label{sec:exp}

We evaluate GDHC on both base mixers, compare decay and erasure separately and together, and examine how state propagation changes. A1B provides downstream results and diagnostics at two training budgets, while A500M supports component and decay-placement ablations.

\subsection{Evaluation protocol}
\label{sec:exp:setup}

\paragraph{Models.}
Experiments use decoder-only mixture-of-experts Transformers trained from scratch on a proprietary corpus. A1B has $30$ layers, $7$B total parameters, and $0.91$B active parameters; A500M has $18$ layers, $4$B total, and $0.55$B active. Both use hidden size $1024$, rotary position embeddings~\citep{su2024roformer}, gated linear units~\citep{shazeer2020glu}, per-head query--key normalization~\citep{henry2020qknorm}, and sparsely gated MoE layers~\citep{shazeer2017moe} in the LatentMoE form~\citep{elango2026latentmoe}, with top-$5$ routing over 256 experts plus one shared expert. Independent-seed repeats and cost measurements additionally use A700M, a separately configured four-stream MoE model with $0.71$B active parameters whose training setup differs from that of A500M and A1B; the seed repeats use a $23.5$B-token budget, and within each A700M comparison only the residual connection differs (Appendix~\ref{app:seeds}).

\paragraph{Optimization.}
A500M and A1B use Muon and AdamW (Appendix~\ref{app:repro}), a peak learning rate of $10^{-3}$, weight decay of $0.1$, gradient clipping at global norm $1.0$, and bf16 computation with fp32 master gradients. A warmup-stable-decay schedule starts with $750$ warmup steps. Each step processes $2^{20}$ tokens at sequence length $8192$. All HC-based models use four residual streams and the same single-stream initialization for the mapping heads as mHC~\citep{xie2025mhc}, under which read and write gates initially depend only on their static biases. Within each base/variant pair, the corpus, seed, data order, optimizer, and learning-rate schedule are identical. Table~\ref{tab:config} and Appendix~\ref{app:impl} provide the remaining settings.

\paragraph{Evaluation.}
Matched A1B checkpoints are evaluated on ten tasks spanning exams, knowledge, science, and reasoning (Appendix~\ref{app:downstream}); group and overall scores are unweighted task means. Training cross-entropy is smoothed as $\mathrm{EMA}\leftarrow0.99\,\mathrm{EMA}+0.01\,\mathrm{loss}$; reported training PPL is $\exp(\mathrm{EMA})$. Held-out loss is measured on fixed validation data from five domains (general knowledge, code, STEM, mathematics, and multilingual text), each with $8{,}192$ sequences of $8{,}192$ tokens, and combined with domain weights $(4,18,7,7,2)/38$ (Appendix~\ref{app:heldout}). A1B is evaluated at $52.43$B tokens and $83.89$B tokens, and A500M at $52.43$B tokens. The A500M and A1B comparisons use one seed and a shared data order. Appendix~\ref{app:noise} reports same-seed reruns. We compare GDHC with its iHC and mHC bases and report training loss for Deep Delta Learning (DDL)~\citep{zhang2026ddl} with four value channels per feature at $52.43$B tokens.

\subsection{Performance with learned and identity mixers}
\label{sec:exp:main}

Table~\ref{tab:main} reports A1B downstream scores. At $52.43$B and $83.89$B tokens, GDHC raises the unweighted ten-task mean over iHC by $1.30$ and $0.86$ points, and over mHC by $0.13$ and $0.25$ points, respectively; these gains use unrounded task means. Task-level wins are $8/10$ and $7/10$ for iHC, and $6/10$ and $7/10$ for mHC. \GDHCi{} achieves the highest overall score at both checkpoints. Paired-bootstrap $95\%$ intervals over the evaluation examples support positive ten-task gains on iHC at both budgets, $[+0.54,+2.08]$ and $[+0.12,+1.59]$ points. The corresponding intervals for mHC are $[-0.57,+0.82]$ and $[-0.44,+0.92]$ (Appendix~\ref{app:bootstrap}). These intervals reflect sampling of evaluation examples at fixed checkpoints. For each method the two checkpoints come from the same training run. For context, training the mHC base $60\%$ longer lowers its held-out loss by $0.0192$ while raising its ten-task mean by $0.88$ points.

At both budgets, \GDHCi{} outperforms its base on all four exams and \GDHCm{} on three.

\begin{samepage}
We compare with DDL by training loss at $52.43$B tokens, using its token-axis compressor without embedding convolution (DDL-TC without EC; Appendix~\ref{app:ddl}). DDL reaches $1.7209$ with convolution width $1$ and $1.7152$ with the reference width $4$. Both GDHC variants are below the width-$4$ configuration, by $0.0112$ for \GDHCi{} and $0.0093$ for \GDHCm{}.
\par\end{samepage}

GDHC lowers training loss at both budgets; at $83.89$B tokens the gaps are $-0.0047$ on iHC and $-0.0014$ on mHC. Appendix Table~\ref{tab:a1b} reports the trajectory. Held-out loss falls in all five domains. At $52.43$B and $83.89$B tokens, the weighted mean falls by $0.0031$ and $0.0036$ on iHC and by $0.0049$ and $0.0012$ on mHC. All seven A500M variants with validation measurements (Tables~\ref{tab:a500m} and~\ref{tab:components}) likewise improve on their bases in every domain (Appendix~\ref{app:heldout}).

\begin{samepage}
\textbf{Measured cost.} On matched A700M pairs with identical hardware and batch settings, GDHC adds $1.6\%$ on iHC and $2.8\%$ on mHC to training step time, and $0.08$ and $0.12$ GB to peak memory per device. With the gates and the $4\times4$ transition fused into one kernel, decoding GPU time per step increases by $0.14$--$0.19\%$ and $1.9$--$2.2\%$, respectively (Appendix~\ref{app:cost}). The retention heads alone add about $0.02$--$0.03\%$ to active parameters. Including the normalization gains, the increase is about $0.06\%$ on A500M and A1B (Appendix~\ref{app:repro}). The attention KV cache is unchanged.
\par\end{samepage}

\begin{table}[tb]
\centering
\caption{\textbf{A1B downstream scores (\%) and training loss.} Avg. and Overall give unweighted means by group and across all ten tasks. $\Delta$ gives the change in points from the matching base, computed before rounding. Bold marks the best task scores and means at each budget.}
\label{tab:main}
\newcommand{\blockrow}[2]{\multicolumn{16}{l}{\strut\thd{#1B tokens}\enspace\smallhead{#2K steps}}\\[.45pt]}
\renewcommand{\arraystretch}{1.13}
\setlength{\tabcolsep}{1.34pt}
\fontsize{8.35}{10.05}\selectfont
\arrayrulecolor{ernieBodyRule}
\begin{tabular}{l ccccc @{\hspace{4pt}}cccc @{\hspace{4pt}}c @{\hspace{4pt}}ccc @{\hspace{5pt}}cc}
\toprule
& \multicolumn{5}{c}{\thd{Exams}} & \multicolumn{4}{c}{\thd{Knowledge}} & \multicolumn{1}{c}{\thd{Science}} & \multicolumn{3}{c}{\thd{Reasoning}} & \multicolumn{2}{c}{\thd{All tasks}}\\
\cmidrule(lr){2-6}\cmidrule(lr){7-10}\cmidrule(lr){11-11}\cmidrule(lr){12-14}\cmidrule(lr){15-16}
\smallhead{Method} & \smallhead{CMMLU} & \smallhead{MMLU} & \smallhead{Redux} & \smallhead{Pro} & \smallhead{Avg.} & \smallhead{Hotpot} & \smallhead{PopQA} & \smallhead{CSimpleQA} & \smallhead{Avg.} & \smallhead{GPQA} & \smallhead{Wino} & \smallhead{BBH} & \smallhead{Avg.} & \smallhead{Overall} & \smallhead{$\Delta$}\\
\midrule
\blockrow{52.43}{50.00}
iHC & $35.98$ & $37.87$ & $39.71$ & $16.21$ & $32.44$ & $15.66$ & $\mathbf{12.54}$ & $\mathbf{8.22}$ & $\mathbf{12.14}$ & $22.70$ & $49.17$ & $29.81$ & $39.49$ & $26.79$ & \textcolor{Slate!75}{---}\\
\rowcolor{pcoolL} \textbf{\GDHCi} & $\mathbf{37.70}$ & $\mathbf{41.41}$ & $\mathbf{42.02}$ & $\mathbf{16.64}$ & $\mathbf{34.44}$ & $\mathbf{16.04}$ & $12.33$ & $7.88$ & $12.08$ & $25.76$ & $51.22$ & $\mathbf{29.91}$ & $40.57$ & $\mathbf{28.09}$ & \textcolor{Deep}{$+1.30$}\\
\addlinespace[1.7pt]
mHC & $35.94$ & $38.14$ & $38.90$ & $15.31$ & $32.07$ & $15.41$ & $11.72$ & $7.31$ & $11.48$ & $\mathbf{29.44}$ & $\mathbf{52.80}$ & $29.00$ & $\mathbf{40.90}$ & $27.40$ & \textcolor{Slate!75}{---}\\
\rowcolor{pwarmL} \textbf{\GDHCm} & $36.51$ & $38.53$ & $39.50$ & $15.18$ & $32.43$ & $15.39$ & $11.79$ & $\mathbf{8.22}$ & $11.80$ & $28.82$ & $51.78$ & $29.58$ & $40.68$ & $27.53$ & \textcolor{Deep}{$+0.13$}\\
\addlinespace[1.4pt]\arrayrulecolor{black!32}\midrule\arrayrulecolor{ernieBodyRule}
\blockrow{83.89}{80.00}
iHC & $40.38$ & $43.27$ & $45.57$ & $17.97$ & $36.80$ & $16.40$ & $12.34$ & $8.94$ & $\mathbf{12.56}$ & $26.26$ & $49.88$ & $\mathbf{32.15}$ & $41.02$ & $29.32$ & \textcolor{Slate!75}{---}\\
\rowcolor{pcoolL} \textbf{\GDHCi} & $\mathbf{42.98}$ & $\mathbf{45.92}$ & $\mathbf{47.29}$ & $\mathbf{18.96}$ & $\mathbf{38.79}$ & $\mathbf{16.83}$ & $11.30$ & $\mathbf{9.09}$ & $12.41$ & $25.66$ & $\mathbf{51.78}$ & $31.92$ & $\mathbf{41.85}$ & $\mathbf{30.17}$ & \textcolor{Deep}{$+0.86$}\\
\addlinespace[1.7pt]
mHC & $38.36$ & $40.39$ & $42.01$ & $17.53$ & $34.57$ & $15.69$ & $\mathbf{12.51}$ & $8.69$ & $12.30$ & $27.53$ & $50.75$ & $29.37$ & $40.06$ & $28.28$ & \textcolor{Slate!75}{---}\\
\rowcolor{pwarmL} \textbf{\GDHCm} & $38.89$ & $40.50$ & $42.67$ & $16.95$ & $34.75$ & $16.19$ & $11.57$ & $8.85$ & $12.20$ & $\mathbf{28.96}$ & $49.80$ & $30.96$ & $40.38$ & $28.53$ & \textcolor{Deep}{$+0.25$}\\
\midrule
\multicolumn{16}{l}{\thd{Training loss $\downarrow$}\enspace\smallhead{52.43B tokens, EMA}\hspace{1em}\smallhead{Only training loss is reported for DDL-TC without EC (Appendix~\ref{app:ddl}).}}\\[1pt]
\multicolumn{16}{c}{\smallhead{DDL-TC (width 4)}\enspace$1.7152$\hspace{1.8em}\smallhead{DDL-TC (width 1)}\enspace$1.7209$\hspace{1.8em}\smallhead{\GDHCi}\enspace$\mathbf{1.7040}$\hspace{1.8em}\smallhead{\GDHCm}\enspace$1.7059$}\\
\bottomrule
\end{tabular}
\arrayrulecolor{ernieBodyRule}
\end{table}

\subsection{Adding erasure and varying decay placement}
\label{sec:exp:ablation}

\begin{table}[!htb]
\centering
\caption{\textbf{A500M training perplexity at $52.43$B tokens.} Each $\Delta$ is relative to the corresponding base. For mHC we report the mean and sample standard deviation of two same-seed runs. Other entries use one run each. All runs share the seed and data order.}
\label{tab:a500m}
\small
\setlength{\tabcolsep}{5pt}
\begin{tabular}{lrr@{\hspace{1.8em}}lrr}
\toprule
\multicolumn{3}{c}{\thd{identity base, $\mathbf{B}_l=\mathbf{I}$}} & \multicolumn{3}{c}{\thd{doubly stochastic base, $\mathbf{B}_l=\mathrm{SK}(\mathbf{u}^{\mathrm{res}}_l)^\top$}} \\
\cmidrule(lr){1-3}\cmidrule(lr){4-6}
\subhead{Variant} & \multicolumn{1}{c}{\subhead{PPL}} & \multicolumn{1}{c}{\subhead{$\Delta$}} & \subhead{Variant} & \multicolumn{1}{c}{\subhead{PPL}} & \multicolumn{1}{c}{\subhead{$\Delta$}} \\
\midrule
iHC & $5.876$ & \multicolumn{1}{c}{---} & mHC & $5.875\pm0.005$ & \multicolumn{1}{c}{---} \\
\quad ${+}$ decay, dense & $5.863$ & $-0.013$ & \quad ${+}$ decay, dense & $5.861$ & $-0.014$ \\
\quad ${+}$ erase & $5.860$ & $-0.016$ & \quad ${+}$ erase & $5.856$ & $-0.019$ \\
\quad ${+}$ decay ${+}$ erase, dense & $5.856$ & $-0.020$ & \quad ${+}$ decay ${+}$ erase, dense & $5.850$ & $-0.025$ \\
\addlinespace[2pt]
\cellcolor{pcoolL}\quad \textbf{\GDHCi}, $s{=}5$ & \cellcolor{pcoolL}$\mathbf{5.855}$ & \cellcolor{pcoolL}$\mathbf{-0.021}$ & \cellcolor{pwarmL}\quad \textbf{\GDHCm}, $s{=}5$ & \cellcolor{pwarmL}$\mathbf{5.842}$ & \cellcolor{pwarmL}$\mathbf{-0.033}$ \\
\bottomrule
\end{tabular}
\end{table}

Dense decay alone reduces training PPL by $0.013$ on iHC and $0.014$ on mHC. Erasure alone gives larger reductions of $0.016$ and $0.019$ (Table~\ref{tab:a500m}). The dense combination improves on decay alone by $0.007$ and $0.011$ and on erasure alone by $0.004$ and $0.006$, respectively. The latter differences correspond to $0.0007$ and $0.0010$ in log loss (Appendix~\ref{app:components}). At $s=5$, \GDHCm{} improves on erase-only by $0.0024$ in log loss.

Stride $5$ uses $8$ of the $36$ decay sites. Its PPL is $0.001$ lower than dense placement on iHC and $0.008$ lower on mHC (see Appendix~\ref{app:noise} for run-to-run variation). We use this sparser setting on A1B.

\textbf{Independent seeds and a fixed erase key.} On A700M, \GDHCi{} lowers held-out loss relative to iHC in all five domains across three paired seeds, by $0.0033\pm0.0010$ overall (mean $\pm$ sample SD). Erasure alone yields a mean reduction of $0.0027$ and the full configuration yields a further $0.0006$. The write-tied key outperforms a fixed key $\mathbf{1}/\sqrt{n}$ in four of five seeds, by $0.0008$ on average. On mHC, \GDHCm{} lowers loss by $0.0025$ in one paired run, improving all five domains (Appendix~\ref{app:seeds}).

\subsection{State Dynamics under Retention Control}
\label{sec:exp:dynamics}

We next ask whether the performance gains coincide with the internal behavior targeted by GDHC: limiting accumulated carried-state growth while preserving the ability to revise the residual state.

\begin{figure}[htbp]
\centering
\includegraphics[width=0.95\textwidth]{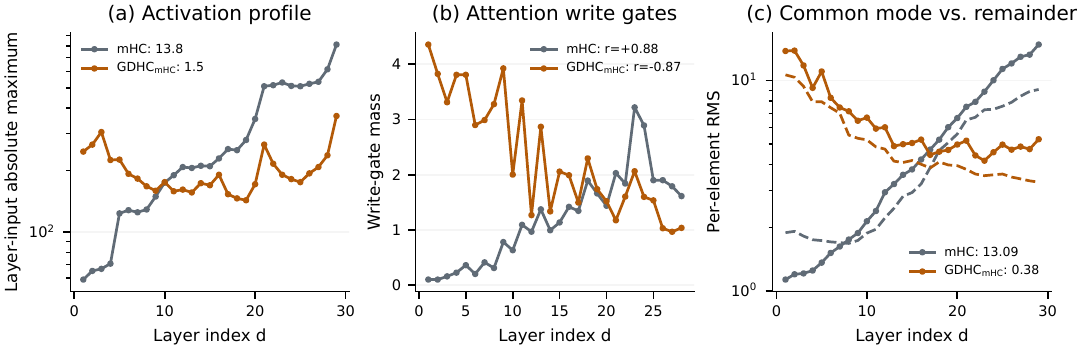}
\caption{\textbf{GDHC flattens activation profiles and redistributes write-gate mass.} A1B models with the mHC base at step $50.00$K: (a) the activation-maximum ratio falls from $13.8$ to $1.5$; (b) write-gate mass shifts toward shallower layers; (c) common-mode RMS decreases across depth. Solid and dashed lines in (c) denote the common mode and remainder.}
\label{fig:ramp}
\end{figure}

\textbf{Activation profiles.} On A1B mHC at $52.43$B tokens, GDHC lowers the activation maximum at the last included layer from $812$ to $366$ while the value at the first included layer rises from $59$ to $246$; the deep-to-shallow ratio falls from $13.8$ to $1.5$ (Figure~\ref{fig:ramp}(a)). GDHC thus flattens the depth profile rather than uniformly shrinking the residual state.

Common-mode measurements directly revisit Section~\ref{sec:obs:carrier} and the component most directly affected by retention control. Under GDHC, the deep-to-shallow RMS ratio falls from $13.09$ to $0.38$ on mHC and from $13.40$ to $1.05$ on iHC (Table~\ref{tab:commonmode}), turning strong baseline accumulation into a decline on mHC and a nearly flat profile on iHC. Importantly, this does not correspond to uniformly smaller activations: depth-averaged common-mode RMS increases from $5.40$ to $6.53$ on mHC while decreasing from $6.88$ to $5.67$ on iHC. The consistent effect is therefore reduced depth-wise accumulation, matching the intended role of explicit retention control.

\textbf{Gate allocation.} The change extends beyond state magnitude: the learned residual interface also reallocates reading and writing. Median attention write-gate mass rises from $1.24$ to $2.03$ and read width from $2.13$ to $2.87$, while the correlation of write mass with depth reverses from $+0.88$ to $-0.87$ (Figure~\ref{fig:ramp}(b)). Similar trends persist at 83.89B tokens and on the identity base (Table~\ref{tab:diag80}). Thus, explicit retention control changes not only how much state is carried across depth, but also how the model allocates subsequent reads and writes.

\textbf{Relative state change.} To characterize local state revision, we measure net state change relative to the sub-layer input (Equation~\ref{eq:rho}). At $52.43$B tokens, the median attention-layer ratio rises from $0.200$ to $0.273$ on mHC and from $0.147$ to $0.289$ on iHC, with the same pattern at the later checkpoint. Flatter depth profiles therefore coexist with larger median relative net state changes under GDHC.

\section{Related Work}
\label{sec:related}

\paragraph{Expanding and stabilizing residual pathways.}
Residual connections~\citep{he2016deep} provide a direct path through depth. DenseFormer~\citep{pagliardini2024denseformer}, DeepCrossAttention~\citep{heddes2025dca}, and MUDDFormer~\citep{xiao2025muddformer} increase its flexibility through learned aggregation and expanded states. HC introduces multiple streams with learned read, write, and mixing maps~\citep{zhu2025hyper}; Frac-Connections reduces their memory traffic~\citep{zhu2025frac}; and mHC constrains mixing for stable propagation~\citep{xie2025mhc}. Subsequent work studies mixer parameterizations~\citep{yang2026mhc,zhou2026kromhc,dandachi2026gomhc,gu2026temper,sengupta2026jpmhc} and the feasible set itself~\citep{wang2026birkhoff,liu2026shc}, as well as stream expansion~\citep{zhang2026xhc}, collapse~\citep{alimaskina2026analyzing}, and causal importance~\citep{peng2026ablate}. GDHC is orthogonal to these mixer designs: it retains the chosen base mixer and adds explicit control over carried-state retention.

\paragraph{Updating representations across depth.}
Highway Networks gate shortcut retention~\citep{srivastava2015highway}, while MRLA~\citep{fang2023mrla}, DenseFormer~\citep{pagliardini2024denseformer}, Attention Residuals~\citep{kimi2026attnres}, and Delta Attention Residuals~\citep{luo2026deltaattnres} modify how information is aggregated across layers. Deep Delta Learning (DDL) applies gated rank-one rewriting in feature space, with erase and write coupled through a shared strength~\citep{zhang2026ddl}. GDHC instead preserves the existing multi-stream mixer and read/write interface, applies the rank-one edit in stream space, and parameterizes decay, erase, and write strengths separately. Section~\ref{sec:exp:main} provides the corresponding empirical comparison.

\paragraph{Decay and delta rules in sequence models.}
Fast-weight programmers~\citep{schlag2021linear} and DeltaNet~\citep{yang2024deltanet} use structured memory updates. Gated linear attention~\citep{yang2024gla} and Gated DeltaNet~\citep{yang2025gdn} introduce adaptive forgetting; Kimi Linear uses finer-grained decay~\citep{kimi2025linear}; and Gated DeltaNet-2 decouples erase and write gates \citep{hatamizadeh2026gdn2}. GDHC adapts these primitives to multi-stream residual pathways: retention acts in stream space, its directional erase key is tied to the current write map, and the resulting transition composes with an existing base mixer.

\section{Conclusion}

Stable residual mixing alone does not determine how much state should persist across depth. Doubly stochastic mixing preserves a stream-average component, and measurements show it accumulates disproportionately in trained models. GDHC makes retention explicit through global decay and write-aligned erasure, keeping the existing mixer and read/write interface. Across both mHC and iHC it lowers training and held-out loss and flattens activation profiles while increasing median local state change. A1B downstream means rise on both bases, with larger gains on iHC. On A700M, measured overhead is $1.6$--$2.8\%$ in training step time and at most $2.2\%$ in decoding GPU time per step. Retention therefore belongs alongside mixing as a design dimension for multi-stream residual networks.

\begin{samepage}
\subsubsection*{Reproducibility Statement}
Section~\ref{sec:method} defines the update, gate equations, and decay placement. Appendix~\ref{app:carrier} derives the operator properties; Appendices~\ref{app:impl}--\ref{app:noise} document implementation, diagnostics, checkpoints, and evaluation metadata. Appendices~\ref{app:heldout}--\ref{app:repro} add the held-out protocol, paired-bootstrap intervals, the seed repeats, cost measurements, and the optimizer, expert-layer, and parameter-counting settings. The pre-training corpus is proprietary.
\par\end{samepage}

\subsubsection*{AI Use Statement}
Generative AI tools assisted with language editing, manuscript organization, figure prototyping, and analysis and plotting code. DeepSeek-V4-Flash~\citep{deepseek2026v4} was additionally used as the automated judge for the three open-ended knowledge benchmarks described in Appendix~\ref{app:downstream}. The authors' research workflow produced the architecture, training runs, evaluation data, and reported measurements. The authors take responsibility for the claims, results, and materials in this paper.

\subsubsection*{Ethics Statement}
This study modifies Transformer residual pathways and evaluates research checkpoints using pre-training loss and public benchmarks. It includes no new human-subject study or model-weight release. The checkpoints may inherit biases and data-related limitations from the pre-training corpus; the evaluations do not determine whether GDHC changes those properties.

\subsubsection*{Acknowledgments}
This work was supported by the Beijing Nova Program (No.~20250484895).

\clearpage
\bibliographystyle{plainnat}
\bibliography{references}

@inproceedings{he2016deep,
  title={Deep residual learning for image recognition},
  author={He, Kaiming and Zhang, Xiangyu and Ren, Shaoqing and Sun, Jian},
  booktitle={Proceedings of the IEEE conference on computer vision and pattern recognition},
  pages={770--778},
  year={2016}
}

@inproceedings{xiao2025muddformer,
  title={{MUDDFormer}: Breaking residual bottlenecks in transformers via multiway dynamic dense connections},
  author={Xiao, Da and Meng, Qingye and Li, Shengping and Yuan, Xingyuan},
  booktitle={International Conference on Machine Learning},
  year={2025}
}

@inproceedings{zhu2025hyper,
  title={Hyper-connections},
  author={Zhu, Defa and Huang, Hongzhi and Huang, Zihao and Zeng, Yutao and Mao, Yunyao and Wu, Banggu and Min, Qiyang and Zhou, Xun},
  booktitle={International Conference on Learning Representations},
  year={2025}
}

@inproceedings{xie2025mhc,
  title={{mHC}: Manifold-constrained hyper-connections},
  author={Xie, Zhenda and Wei, Yixuan and Cao, Huanqi and Zhao, Chenggang and Deng, Chengqi and Li, Jiashi and Dai, Damai and Gao, Huazuo and Xu, Mingyu and Yu, Kuai and others},
  booktitle={International Conference on Machine Learning},
  pages={139786--139802},
  year={2026}
}

@article{yang2026mhc,
  title={{mHC-lite}: You Don't Need 20 {Sinkhorn-Knopp} Iterations},
  author={Yang, Yongyi and Gao, Jianyang},
  journal={arXiv preprint arXiv:2601.05732},
  year={2026}
}

@article{alimaskina2026analyzing,
  title={Analyzing Stream Collapse in Hyper-Connections: From Diagnosis to Mitigation},
  author={Alimaskina, Ekaterina and Molodtsov, Gleb and Beznosikov, Aleksandr},
  journal={arXiv preprint arXiv:2606.03483},
  year={2026}
}

@article{peng2026ablate,
  title={Ablate and Rescue: A Causal Analysis of Residual Stream Hyper-Connections},
  author={Peng, William and Rai, Josheev and Tseng, Kevin and Wang, Siwei and Wu, Sean},
  journal={arXiv preprint arXiv:2603.14833},
  year={2026}
}

@article{zhang2026xhc,
  title={{xHC}: Expanded Hyper-Connections},
  author={Zhang, Xiangdong and Qin, Xiaohan and Zou, Sunan and Dai, Tuo and Shi, Xiaoming and Wu, Huaijin and Yang, Yebin and Xia, Zhuo and Zhang, Shaofeng and Yao, Lin and others},
  journal={arXiv preprint arXiv:2607.14530},
  year={2026}
}

@inproceedings{zhou2026kromhc,
  title={{KromHC}: Manifold-Constrained Hyper-Connections with {Kronecker}-Product Residual Matrices},
  author={Zhou, Wuyang and Gu, Yuxuan and Iacovides, Giorgos and Mandic, Danilo},
  booktitle={International Conference on Machine Learning},
  year={2026}
}

@article{deepseek2026v4,
  title={{DeepSeek-V4}: Towards Highly Efficient Million-Token Context Intelligence},
  author={{DeepSeek-AI}},
  journal={arXiv preprint arXiv:2606.19348},
  year={2026}
}

@article{zhu2025frac,
  title={Frac-Connections: Fractional Extension of Hyper-Connections},
  author={Zhu, Defa and Huang, Hongzhi and Zhou, Jundong and Huang, Zihao and Zeng, Yutao and Wu, Banggu and Min, Qiyang and Zhou, Xun},
  journal={arXiv preprint arXiv:2503.14125},
  year={2025}
}

@article{liu2026shc,
  title={Beyond the {Birkhoff} Polytope: Spectral-Sphere-Constrained Hyper-Connections},
  author={Liu, Zhaoyi and Zhang, Haichuan and Li, Ang},
  journal={arXiv preprint arXiv:2603.20896v1},
  year={2026}
}

@article{dandachi2026gomhc,
  title={{go-$m$HC}: Direct Parameterization of Manifold-Constrained Hyper-Connections via Generalized Orthostochastic Matrices},
  author={Dandachi, Torque and Diggs-Galligan, Sophia},
  journal={arXiv preprint arXiv:2604.02309},
  year={2026}
}

@article{sengupta2026jpmhc,
  title={{JPmHC} Dynamical Isometry via Orthogonal Hyper-Connections},
  author={Sengupta, Biswa and Wang, Jinhua and Brunswic, Leo},
  journal={arXiv preprint arXiv:2602.18308},
  year={2026}
}

@article{gu2026temper,
  title={{TEMPER}: Tensorized Efficient Manifold-constrained Parameterization for Expressive Residual Routing},
  author={Gu, Yuxuan and Zhou, Wuyang and Xing, Huijun and Mandic, Danilo},
  journal={arXiv preprint arXiv:2608.07851},
  year={2026}
}

@article{wang2026birkhoff,
  title={Accelerating {Birkhoff} Projection for Manifold-Constrained Hyper-Connections},
  author={Wang, Chenrui and Qiu, Yixuan},
  journal={arXiv preprint arXiv:2606.07574},
  year={2026}
}

@article{kimi2026attnres,
  title={Attention Residuals},
  author={{Kimi Team}},
  journal={arXiv preprint arXiv:2603.15031},
  year={2026}
}

@article{zhang2026ddl,
  title={Deep Delta Learning},
  author={Zhang, Yifan and Liu, Yifeng and Wang, Mengdi and Gu, Quanquan},
  journal={arXiv preprint arXiv:2601.00417v5},
  year={2026}
}

@inproceedings{fang2023mrla,
  title={Cross-Layer Retrospective Retrieving via Layer Attention},
  author={Fang, Yanwen and Cai, Yuxi and Chen, Jintai and Zhao, Jingyu and Tian, Guangjian and Li, Guodong},
  booktitle={International Conference on Learning Representations},
  year={2023}
}

@article{srivastava2015highway,
  title={Highway Networks},
  author={Srivastava, Rupesh Kumar and Greff, Klaus and Schmidhuber, J{\"u}rgen},
  journal={arXiv preprint arXiv:1505.00387},
  year={2015}
}

@inproceedings{pagliardini2024denseformer,
  title={{DenseFormer}: Enhancing Information Flow in Transformers via Depth Weighted Averaging},
  author={Pagliardini, Matteo and Mohtashami, Amirkeivan and Fleuret, Fran{\c{c}}ois and Jaggi, Martin},
  booktitle={Advances in Neural Information Processing Systems},
  year={2024}
}

@inproceedings{menghani2025laurel,
  title={{LAuReL}: Learned Augmented Residual Layer},
  author={Menghani, Gaurav and Kumar, Ravi and Kumar, Sanjiv},
  booktitle={International Conference on Machine Learning},
  year={2025}
}

@inproceedings{heddes2025dca,
  title={{DeepCrossAttention}: Supercharging Transformer Residual Connections},
  author={Heddes, Mike and Javanmard, Adel and Axiotis, Kyriakos and Fu, Gang and Bateni, MohammadHossein and Mirrokni, Vahab},
  booktitle={International Conference on Machine Learning},
  year={2025}
}

@article{luo2026deltaattnres,
  title={Delta Attention Residuals},
  author={Luo, Cheng and Cai, Zefan and Hu, Junjie},
  journal={arXiv preprint arXiv:2605.18855},
  year={2026}
}

@inproceedings{schlag2021linear,
  title={Linear Transformers Are Secretly Fast Weight Programmers},
  author={Schlag, Imanol and Irie, Kazuki and Schmidhuber, J{\"u}rgen},
  booktitle={International Conference on Machine Learning},
  year={2021}
}

@inproceedings{yang2024deltanet,
  title={Parallelizing Linear Transformers with the Delta Rule over Sequence Length},
  author={Yang, Songlin and Wang, Bailin and Zhang, Yu and Shen, Yikang and Kim, Yoon},
  booktitle={Advances in Neural Information Processing Systems},
  pages={115491--115522},
  year={2024}
}

@inproceedings{yang2025gdn,
  title={Gated Delta Networks: Improving {Mamba2} with Delta Rule},
  author={Yang, Songlin and Kautz, Jan and Hatamizadeh, Ali},
  booktitle={International Conference on Learning Representations},
  year={2025}
}

@article{kimi2025linear,
  title={{Kimi Linear}: An Expressive, Efficient Attention Architecture},
  author={{Kimi Team}},
  journal={arXiv preprint arXiv:2510.26692},
  year={2025}
}

@article{hatamizadeh2026gdn2,
  title={Gated {DeltaNet-2}: Decoupling Erase and Write in Linear Attention},
  author={Hatamizadeh, Ali and Choi, Yejin and Kautz, Jan},
  journal={arXiv preprint arXiv:2605.22791},
  year={2026}
}

@inproceedings{yang2024gla,
  title={Gated Linear Attention Transformers with Hardware-Efficient Training},
  author={Yang, Songlin and Wang, Bailin and Shen, Yikang and Panda, Rameswar and Kim, Yoon},
  booktitle={International Conference on Machine Learning},
  year={2024}
}

@inproceedings{grazzi2025unlocking,
  title={Unlocking State-Tracking in Linear {RNNs} Through Negative Eigenvalues},
  author={Grazzi, Riccardo and Siems, Julien and Zela, Arber and Franke, J{\"o}rg K. H. and Hutter, Frank and Pontil, Massimiliano},
  booktitle={International Conference on Learning Representations},
  year={2025}
}

@article{qwen2026next,
  title={On the Design of {Qwen3.8-Next} Architecture: Evaluation, Efficiency, and Training Stability},
  author={Qiu, Zihan and Wang, Zekun and Li, Xiao and Li, Yanpeng and Xu, Yang and Wang, Yixuan and Zhang, Huaqing and Men, Rui and Mao, Bochao and Zhang, Chengruidong and others},
  journal={arXiv preprint arXiv:2608.30320},
  year={2026}
}

@misc{zai2026glm53flash,
  title={{GLM-5.3-Flash}},
  author={{Z.ai}},
  year={2026},
  howpublished={\url{https://huggingface.co/zai-org/GLM-5.3-Flash}},
  note={Model card. Accessed 2026-09-06}
}

@misc{tencent2026hy4,
  title={{Hy4} Preview},
  author={{Tencent Hy Team}},
  year={2026},
  howpublished={\url{https://huggingface.co/tencent/Hy4-preview}},
  note={Model card. Accessed 2026-09-06}
}

@inproceedings{hendrycks2021mmlu,
  title={Measuring Massive Multitask Language Understanding},
  author={Hendrycks, Dan and Burns, Collin and Basart, Steven and Zou, Andy and Mazeika, Mantas and Song, Dawn and Steinhardt, Jacob},
  booktitle={International Conference on Learning Representations},
  year={2021}
}

@inproceedings{wang2024mmlupro,
  title={{MMLU-Pro}: A More Robust and Challenging Multi-Task Language Understanding Benchmark},
  author={Wang, Yubo and Ma, Xueguang and Zhang, Ge and Ni, Yuansheng and Chandra, Abhranil and Guo, Shiguang and Ren, Weiming and Arulraj, Aaran and He, Xuan and Jiang, Ziyan and others},
  booktitle={Advances in Neural Information Processing Systems},
  year={2024}
}

@inproceedings{gema2024mmluredux,
  title={Are We Done with {MMLU}?},
  author={Gema, Aryo Pradipta and Leang, Joshua Ong Jun and Hong, Giwon and Devoto, Alessio and Mancino, Alberto Carlo Maria and Saxena, Rohit and He, Xuanli and Zhao, Yu and Du, Xiaotang and Madani, Mohammad Reza Ghasemi and others},
  booktitle={Conference of the North American Chapter of the Association for Computational Linguistics},
  year={2025}
}

@inproceedings{li2023cmmlu,
  title={{CMMLU}: Measuring Massive Multitask Language Understanding in {Chinese}},
  author={Li, Haonan and Zhang, Yixuan and Koto, Fajri and Yang, Yifei and Zhao, Hai and Gong, Yeyun and Duan, Nan and Baldwin, Timothy},
  booktitle={Findings of the Association for Computational Linguistics: ACL},
  year={2024}
}

@inproceedings{yang2018hotpotqa,
  title={{HotpotQA}: A Dataset for Diverse, Explainable Multi-hop Question Answering},
  author={Yang, Zhilin and Qi, Peng and Zhang, Saizheng and Bengio, Yoshua and Cohen, William W and Salakhutdinov, Ruslan and Manning, Christopher D},
  booktitle={Conference on Empirical Methods in Natural Language Processing},
  year={2018}
}

@inproceedings{mallen2023popqa,
  title={When Not to Trust Language Models: Investigating Effectiveness of Parametric and Non-Parametric Memories},
  author={Mallen, Alex and Asai, Akari and Zhong, Victor and Das, Rajarshi and Khashabi, Daniel and Hajishirzi, Hannaneh},
  booktitle={Annual Meeting of the Association for Computational Linguistics},
  year={2023}
}

@inproceedings{he2024chinesesimpleqa,
  title={{Chinese} {SimpleQA}: A {Chinese} Factuality Evaluation for Large Language Models},
  author={He, Yancheng and Li, Shilong and Liu, Jiaheng and Tan, Yingshui and Wang, Weixun and Huang, Hui and Bu, Xingyuan and Guo, Hangyu and Hu, Chengwei and Zheng, Boren and others},
  booktitle={Annual Meeting of the Association for Computational Linguistics},
  year={2025}
}

@inproceedings{rein2024gpqa,
  title={{GPQA}: A Graduate-Level {Google}-Proof {Q\&A} Benchmark},
  author={Rein, David and Hou, Betty Li and Stickland, Asa Cooper and Petty, Jackson and Pang, Richard Yuanzhe and Dirani, Julien and Michael, Julian and Bowman, Samuel R},
  booktitle={Conference on Language Modeling},
  year={2024}
}

@inproceedings{sakaguchi2020winogrande,
  title={{WinoGrande}: An Adversarial {Winograd} Schema Challenge at Scale},
  author={Sakaguchi, Keisuke and Le Bras, Ronan and Bhagavatula, Chandra and Choi, Yejin},
  booktitle={AAAI Conference on Artificial Intelligence},
  year={2020}
}

@inproceedings{suzgun2023bbh,
  title={Challenging {BIG-Bench} Tasks and Whether Chain-of-Thought Can Solve Them},
  author={Suzgun, Mirac and Scales, Nathan and Sch{\"a}rli, Nathanael and Gehrmann, Sebastian and Tay, Yi and Chung, Hyung Won and Chowdhery, Aakanksha and Le, Quoc V and Chi, Ed H and Zhou, Denny and Wei, Jason},
  booktitle={Findings of the Association for Computational Linguistics: ACL},
  year={2023}
}

@article{su2024roformer,
  title={{RoFormer}: Enhanced Transformer with Rotary Position Embedding},
  author={Su, Jianlin and Ahmed, Murtadha and Lu, Yu and Pan, Shengfeng and Bo, Wen and Liu, Yunfeng},
  journal={Neurocomputing},
  volume={568},
  pages={127063},
  year={2024}
}

@article{shazeer2020glu,
  title={{GLU} Variants Improve Transformer},
  author={Shazeer, Noam},
  journal={arXiv preprint arXiv:2002.05202},
  year={2020}
}

@inproceedings{henry2020qknorm,
  title={Query-Key Normalization for Transformers},
  author={Henry, Alex and Dachapally, Prudhvi Raj and Pawar, Shubham Shantaram and Chen, Yuxuan},
  booktitle={Findings of the Association for Computational Linguistics: EMNLP 2020},
  pages={4246--4253},
  year={2020}
}

@inproceedings{shazeer2017moe,
  title={Outrageously Large Neural Networks: The Sparsely-Gated Mixture-of-Experts Layer},
  author={Shazeer, Noam and Mirhoseini, Azalia and Maziarz, Krzysztof and Davis, Andy and Le, Quoc and Hinton, Geoffrey and Dean, Jeff},
  booktitle={International Conference on Learning Representations},
  year={2017}
}

@article{elango2026latentmoe,
  title={{LatentMoE}: Toward Optimal Accuracy per {FLOP} and Parameter in Mixture of Experts},
  author={Elango, Venmugil and Bhatia, Nidhi and Waleffe, Roger and Shafipour, Rasoul and Asida, Tomer and Khattar, Abhinav and Assaf, Nave and Golub, Maximilian and Guman, Joey and Mitra, Tiyasa and Zhao, Ritchie and Borkar, Ritika and Zilberstein, Ran and Patwary, Mostofa and Shoeybi, Mohammad and Rouhani, Bita},
  journal={arXiv preprint arXiv:2601.18089},
  year={2026}
}

@article{wei2024simpleqa,
  title={Measuring Short-Form Factuality in Large Language Models},
  author={Wei, Jason and Karina, Nguyen and Chung, Hyung Won and Jiao, Yunxin Joy and Papay, Spencer and Glaese, Amelia and Schulman, John and Fedus, William},
  journal={arXiv preprint arXiv:2411.04368},
  year={2024}
}

@inproceedings{zheng2024sglang,
  title={{SGLang}: Efficient Execution of Structured Language Model Programs},
  author={Zheng, Lianmin and Yin, Liangsheng and Xie, Zhiqiang and Sun, Chuyue and Huang, Jeff and Yu, Cody Hao and Cao, Shiyi and Kozyrakis, Christos and Stoica, Ion and Gonzalez, Joseph E. and Barrett, Clark and Sheng, Ying},
  booktitle={Advances in Neural Information Processing Systems},
  year={2024}
}

\clearpage
\appendix
\section{Additional Analysis and Experimental Details}

\begin{appendixguide}
\appentry{app:carrier}{Retention analysis} & \appentry{app:noise}{Training-loss variation} & \appentry{app:heldout}{Held-out loss} \\
\appentry{app:impl}{Implementation details} & \appentry{app:mech}{Gate diagnostics} & \appentry{app:bootstrap}{Bootstrap intervals} \\
\appentry{app:ihcobs}{iHC diagnostics} & \appentry{app:components}{Control ablations} & \appentry{app:seeds}{Seeds and erase keys} \\
\appentry{app:init}{Gate initialization} & \appentry{app:ddl}{DDL comparison} & \appentry{app:cost}{Training \& decoding cost} \\
\appentry{app:a1b}{A1B loss trajectory} & \appentry{app:neg}{Decay and erase variants} & \appentry{app:repro}{Optimizers \& parameters} \\
\appentry{app:downstream}{Downstream evaluation} & \appentry{app:flow}{DeepSeek-V4-Flash} & \appentry{app:limits}{Limitations} \\
\end{appendixguide}

\subsection{Analysis of the retention controls}
\label{app:carrier}

The analysis first identifies the component preserved by mixing, then quantifies directional erasure and extends the norm bound to approximate bases.

\paragraph{The component preserved by mixing.}
For a nonnegative doubly stochastic $\mathbf{B}_l$, decompose the stream state as
\begin{equation}
    \mathbf{x}_l=\mathbf{1}\bar{\mathbf{x}}_l+\mathbf{x}_l^\perp,
    \qquad \bar{\mathbf{x}}_l=\tfrac{1}{n}\mathbf{1}^\top\mathbf{x}_l,
    \qquad \mathbf{1}^\top\mathbf{x}_l^\perp=0.
\label{eq:stream_decomp}
\end{equation}
The equality $\mathbf{B}_l\mathbf{1}=\mathbf{1}$ fixes the common-mode component, while $\mathbf{1}^\top\mathbf{B}_l=\mathbf{1}^\top$ keeps the zero-mean subspace invariant. A doubly stochastic matrix is a convex combination of permutation matrices, giving spectral norm at most one. Its fixed all-ones direction makes that norm exactly one. Premultiplying the full residual update by $\mathbf{1}^\top/n$ gives Equation~\ref{eq:mean_recur}: the old average persists and the write adds a new contribution. Successive writes can reinforce or cancel one another, so the preserved average establishes a missing attenuation control, not inevitable growth.

\paragraph{How much erasure removes.}
For a unit key $\mathbf{k}$ and $\mathbf{E}=\mathbf{I}-\beta\mathbf{k}\mathbf{k}^\top$,
\begin{equation}
    \lVert\mathbf{E}\mathbf{Y}\rVert_F^2
    =\lVert\mathbf{Y}\rVert_F^2
     -\beta(2-\beta)\lVert\mathbf{k}^\top\mathbf{Y}\rVert_2^2.
\label{eq:erase_energy}
\end{equation}
Expanding $\mathbf{E}^\top\mathbf{E}$ gives $\mathbf{I}-\beta(2-\beta)\mathbf{k}\mathbf{k}^\top$, which yields the identity. For $0\leq\beta\leq2$, the edit is non-expansive. Removal is greatest at $\beta=1$ and vanishes at both endpoints: $\beta=2$ reflects the selected direction without reducing its norm. At any fixed gate, the energy removed also depends on the state's projection onto the key.

\paragraph{Alignment with the common mode.}
A positive write gate gives the tied key a nonzero projection onto the stream-average direction. Let $\mathbf{u}=\mathbf{1}/\sqrt{n}$ and $\mathbf{k}=\mathbf{h}^\top/\lVert\mathbf{h}\rVert_2$ for a positive gate $\mathbf{h}$. Then
\begin{equation}
    (\mathbf{u}^\top\mathbf{k})^2
    =\frac{\bigl(\sum_jh_j\bigr)^2}{n\sum_jh_j^2}
    =\frac{n_{\mathrm{eff}}(\mathbf{h})}{n},
\label{eq:key_align}
\end{equation}
so squared alignment equals gate width divided by $n$. For a nonzero pure common-mode input $\mathbf{Y}=\mathbf{1}\mathbf{q}^\top$, Equation~\ref{eq:erase_energy} gives
\begin{equation}
    \frac{\lVert\mathbf{E}\mathbf{Y}\rVert_F^2}{\lVert\mathbf{Y}\rVert_F^2}
    =1-\beta(2-\beta)\,\frac{n_{\mathrm{eff}}(\mathbf{h})}{n}.
\label{eq:cm_erase}
\end{equation}
At $\beta=1$, erasure removes the fraction $n_{\mathrm{eff}}(\mathbf{h})/n$ of this input's energy. Concentrated writes therefore limit the fraction reachable by a single erase direction, whereas global decay acts on the entire component. When the key is not parallel to $\mathbf{1}$, erasure can also move part of the initially common-mode state into the zero-mean subspace; Equation~\ref{eq:cm_erase} measures the energy of the full edited state. The identity applies to each realized gate.

The identity $\mathbf{k}_l^\top\mathbf{E}_l=(1-\beta_l)\mathbf{k}_l^\top$, together with the write $w_l\mathbf{k}_l\mathbf{v}_l$, gives Equation~\ref{eq:key_recur}. The old coefficient along the key is $a_l(1-\beta_l)$; the new contribution has coefficient $w_l$. On the orthogonal complement, erasure is the identity and only global decay acts on the mixed state. These statements condition on the current key, gates, and base. Their derivatives must also be included when studying the full block Jacobian.

\paragraph{Approximate Sinkhorn bases.}
For a nonnegative approximate base, define
\begin{equation}
    \epsilon_r=\lVert\mathbf{B}_l\mathbf{1}-\mathbf{1}\rVert_\infty,
    \qquad
    \epsilon_c=\lVert\mathbf{1}^\top\mathbf{B}_l-\mathbf{1}^\top\rVert_\infty.
\end{equation}
Since $\lVert\mathbf{E}_l\rVert_2=1$ for a unit key, $n>1$, and any $\beta_l\in[0,2]$, $\lVert\mathbf{B}_l\rVert_2\leq\sqrt{\lVert\mathbf{B}_l\rVert_1\lVert\mathbf{B}_l\rVert_\infty}\leq\sqrt{(1+\epsilon_c)(1+\epsilon_r)}$, and
\begin{equation}
    \lVert\mathbf{M}_l\rVert_2\leq a_l\sqrt{(1+\epsilon_c)(1+\epsilon_r)}.
\end{equation}
An upper bound below one guarantees strict contraction. Applying this bound requires both residuals. Figure~\ref{fig:carrier}(a) reports only an aggregate over one axis.

\subsection{Implementation and diagnostic definitions}
\label{app:impl}

Algorithm~\ref{alg:gdhc} implements the order described in Section~\ref{sec:method}: mix the old state, apply the two retention controls, and add the original branch write. Let $\mathbf{z}$ denote the normalized input to the mapping heads. The global form uses $\mathbf{z}=r\,\mathrm{vec}(\mathbf{x})$. The per-stream form divides each stream by its own RMS, applies a learned gain per feature and stream, and flattens the result. The rank-one correction is evaluated without materializing an erase matrix.

\begin{algorithm}[H]
\caption{One GDHC sub-layer: retention control followed by the original write.}
\label{alg:gdhc}
\small
\textbf{Input:} State $\mathbf{x}\in\mathbb{R}^{n\times C}$, sub-layer index $l$, base type, \texttt{decay\_active} flag, erase limit $\beta_{\max}$.
\begin{enumerate}
\setlength{\itemsep}{1pt}\setlength{\parskip}{0pt}\setlength{\topsep}{3pt}
\item Form $\mathbf{z}$ using the configured normalization before evaluating any of the mapping heads.
\item Compute $\mathbf{H}^{\mathrm{pre}},\mathbf{H}^{\mathrm{post}}$ and $\mathbf{B}$ from the base mapping heads; set $\mathbf{B}\gets\mathbf{I}$ for iHC.
\item Set $\mathbf{y}\gets\mathbf{B}\mathbf{x}$.
\item Set $\mathbf{k}\gets\mathbf{H}^{\mathrm{post}\top}/\max(\lVert\mathbf{H}^{\mathrm{post}}\rVert_2,10^{-12})$.
\item Compute $\beta\gets\beta_{\max}\sigma(\alpha^{\mathrm{er}}_l \boldsymbol{\theta}^{\mathrm{er}\top}_l\mathbf{z}+b^{\mathrm{er}}_l)$.
\item If \texttt{decay\_active} is true, set $a\gets\sigma(\alpha^{\mathrm{dec}}_l \boldsymbol{\theta}^{\mathrm{dec}\top}_l\mathbf{z}+b^{\mathrm{dec}}_l)$; otherwise set $a\gets1$.
\item Apply $\mathbf{y}\gets a[\mathbf{y}-\beta\mathbf{k}(\mathbf{k}^\top\mathbf{y})]$.
\item Compute $\mathbf{v}\gets F(\mathrm{LN}(\mathbf{H}^{\mathrm{pre}}\mathbf{x}))$.
\item Return $\mathbf{y}+\mathbf{H}^{\mathrm{post}\top}\mathbf{v}$.
\end{enumerate}
\end{algorithm}

\begin{table}[H]
\centering
\caption{\textbf{Carried-state operators and parameter costs.} Bounds condition on realized gates, exact bases, and $\beta\in[0,2]$. Base counts assume flattened mapping projections and omit biases/scales; GDHC counts include the retention heads. Per-stream normalization adds $P$ gain parameters per sub-layer when enabled. Here $P=nC$, and $\mathbf{1}_s$ marks a sub-layer that carries a decay head.}
\label{tab:rules}
\small
\begin{tabular}{lcccc}
\toprule
\thd{Method} & \thd{Base $\mathbf{B}_l$} & \thd{Effective $\mathbf{M}_l$} & \thd{Norm bound} & \thd{Parameters per sub-layer} \\
\midrule
HC & unconstrained & $\mathbf{B}_l$ & no fixed bound & $n(n+2)P$ projection weights\\
mHC & Sinkhorn & $\mathbf{B}_l$ & $1$ & $n(n+2)P$ projection weights\\
iHC & $\mathbf{I}$ & $\mathbf{I}$ & $1$ & $2nP$ projection weights\\
\rowcolor{Slate!6} \textbf{GDHC} & mHC or iHC & $a_l\mathbf{E}_l\mathbf{B}_l$ & $\leq a_l$ & $+(1+\mathbf{1}_s)(P+2)$\\
\bottomrule
\end{tabular}
\end{table}

\begin{table}[!htb]
\centering
\caption{\textbf{Model and training settings for A500M and A1B.} The main GDHC configuration uses decay stride $5$, a write-tied erase key, and $\beta_{\max}=1$.}
\label{tab:config}
\fontsize{8.65}{10.25}\selectfont
\setlength{\tabcolsep}{4.35pt}
\begin{tabular}{llccccccc}
\toprule
\thd{Run} & \thd{Comparison} & \thd{$L$} & \thd{$C$} & \thd{Heads} & \thd{Experts/top-$k$} & \thd{$n$} & \thd{Seq.} & \thd{Budget} \\
\midrule
A1B & iHC $\leftrightarrow$ \GDHCi{} & 30 & 1024 & 16 & 256/5 & 4 & 8192 & $52.43$B, $83.89$B \\
A1B & mHC $\leftrightarrow$ \GDHCm{} & 30 & 1024 & 16 & 256/5 & 4 & 8192 & $52.43$B, $83.89$B \\
A500M & iHC $\leftrightarrow$ \GDHCi{} & 18 & 1024 & 8 & 256/5 & 4 & 8192 & $52.43$B \\
A500M & mHC $\leftrightarrow$ \GDHCm{} & 18 & 1024 & 8 & 256/5 & 4 & 8192 & $52.43$B \\
\midrule
\multicolumn{2}{l}{\subhead{GDHC switches}} & \multicolumn{7}{l}{decay + erase; stride $5$; tied key; $\beta_{\max}=1$} \\
\multicolumn{2}{l}{\subhead{Attention}} & \multicolumn{7}{l}{query--key head dim $512$ ($448$ content ${+}$ $64$ rotary);} \\
\multicolumn{2}{l}{} & \multicolumn{7}{l}{value head dim $512$; per-head QK norm} \\
\multicolumn{2}{l}{\subhead{MoE widths}} & \multicolumn{7}{l}{expert width $512$; shared expert $1024{\to}512{\to}1024$; layer $0$ dense, width $2048$} \\
\multicolumn{2}{l}{\subhead{Parameters}} & \multicolumn{7}{l}{A1B: $7$B total, $0.91$B active; A500M: $4$B total, $0.55$B active} \\
\multicolumn{2}{l}{\subhead{Optimizers}} & \multicolumn{7}{l}{Muon (momentum $0.95$; $5$ quintic Newton--Schulz steps; extra scale $0.2$)} \\
\multicolumn{2}{l}{} & \multicolumn{7}{l}{AdamW elsewhere ($\beta_1{=}0.9$, $\beta_2{=}0.95$, $\varepsilon{=}10^{-15}$)} \\
\multicolumn{2}{l}{\subhead{Shared training}} & \multicolumn{7}{l}{seed $42$; peak lr $10^{-3}$; WSD, $750$ warmup steps, floor $0$; weight decay $0.1$; grad clip $1.0$} \\
\multicolumn{2}{l}{} & \multicolumn{7}{l}{bf16 with fp32 master gradients; $1.05$M ($2^{20}$) tokens per step at both scales} \\
\multicolumn{2}{l}{\subhead{Sinkhorn}} & \multicolumn{7}{l}{$20$ iterations in fp32; row softmax, then alternating column/row normalization} \\
\multicolumn{2}{l}{\subhead{Gate numerics}} & \multicolumn{7}{l}{logits in fp32; RMS denominator offset $\varepsilon=10^{-6}$; decay bias $6$; erase bias $-6$} \\
\bottomrule
\end{tabular}
\end{table}

\paragraph{Backbone geometry.}
Attention follows DeepSeek-V4-Flash~\citep{deepseek2026v4} and is not uniform over depth; Table~\ref{tab:config} lists the head dimensions of the majority form. The expert path is LatentMoE~\citep{elango2026latentmoe}: routed experts run inside a per-layer $512$-wide latent entered and left by two shared projections, while the router and the shared expert stay at the model width. Layer $0$ is dense, and the $201$K-entry input and output embeddings are untied. These settings are shared within each A500M and A1B comparison.

\paragraph{Sinkhorn projection.}
A row-wise softmax over the mixing logits supplies the positive matrix. A column normalization follows, then $19$ row--column pairs, for $20$ iterations in fp32 with $10^{-6}$ added to every denominator. If a column sums to $z$ before the last normalization, the corresponding row of $\mathbf{B}_l$ sums to $z/(z+10^{-6})$ before rounding. Column sums of $\mathbf{B}_l$ can deviate further from one after finitely many iterations (Appendix~\ref{app:mech}).

\paragraph{Base mapping-head initialization.}
At initialization, zero projection weights and scales of $0.01$ leave the base maps independent of the token. Read biases of $+3$ on the home stream and $-3$ elsewhere give gates of $0.953$ and $0.047$ and a read width of $1.31$. The home stream rotates each sub-layer. Each write gate starts at $2\sigma(0)=1$.

The mixing bias is $6\mathbf{I}-3$, giving diagonal entries of $0.993$ after row softmax. Separate heads compute decay and erasure. Projections start at zero, scales at $0.01$, and biases at $6$ for decay and $-6$ for erasure; no head parameters are shared across sub-layers. All added parameters use AdamW. Muon's exclusion list names embeddings, biases, the output head, the router, the learned position table, and every GDHC head; scalar scales and biases fall out by rank. Sub-layers without a decay head still apply erasure. Loading a base checkpoint therefore requires initializing the added heads.

We compute gate logits in fp32. The joint A500M and A1B runs use per-stream normalization for the mapping heads. The A500M base and single-control runs and the A1B iHC base use global RMS. For per-stream normalization, $\mathbf{z}$ replaces $r_l\tilde{\mathbf{x}}_l$ in Equations~\ref{eq:decay} and~\ref{eq:erase}. The erase key uses $\mathbf{k}_l=\mathbf{H}^{\mathrm{post}\top}_l/\max(\lVert\mathbf{H}^{\mathrm{post}}_l\rVert_2,10^{-12})$ for numerical protection. The unit-key equalities above apply when this floor is inactive; otherwise $\lVert\mathbf{k}_l\rVert_2\leq1$ and the non-expansive bounds still hold for $\beta_l\in[0,2]$. All main comparisons use the write-tied key; the independently projected option is not evaluated in the main tables, and a fixed common-mode key is compared in Appendix~\ref{app:seeds}. For the counts in Table~\ref{tab:rules}, a flattened input of size $P=nC$ projects to $n^2+2n$ mixing/read/write logits, or $2n$ read/write logits on iHC. Each added scalar head has $P$ projection weights, one scale, and one bias.

\paragraph{Layer-input maxima.}
$A_d$ is the absolute maximum over the input to Transformer layer $d$, taken from the attention branch of that layer. The embedding-facing layer $d=0$ is omitted, and $R=A_{L-1}/A_1$ compares the last and first included layers. This differs from $R_{\mathrm{peak}}=\max_{d\geq1}A_d/A_1$ in Appendix~\ref{app:neg}. Both are max-reductions over tokens and devices, and describe activation scale.

RMS distinguishes broad scale changes from isolated extremes. On mHC at step $50.00$K, the ratio $\max/\mathrm{RMS}$ decreases from $97.6$ to $81.6$ across depth in A500M but increases from $25.9$ to $44.3$ in A1B; growing maxima therefore do not imply the same change in relative outlier severity at both scales.

\paragraph{Logged transfer statistic.}
For the attention branch of layer $d$, the logged statistic $g_d$ in Figure~\ref{fig:carrier}(a) averages $\max_i\sum_j(\mathbf{B}_l)_{ij}$ over tokens: a row sum of $\mathbf{B}_l$, equivalently a column sum of the stored $\mathbf{H}^{\mathrm{res}}_l$. The final normalization keeps $g_d$ near one up to the denominator offset and rounding. This checks the implementation. The transpose direction $\lambda_j=\sum_i(\mathbf{B}_l)_{ij}$ is the one that governs stream-average preservation; Appendix~\ref{app:mech} defines it and reports its measured spread.

\paragraph{Gate summaries.}
For each branch and layer, read and write gates are averaged over tokens, monitored microbatches, and participating devices before computing gate mass and width. Reported width therefore measures the effective width of the averaged gate rather than the mean token-wise width. Layer medians and Pearson depth correlations use $d=1,\ldots,L-2$.

\paragraph{Net state change per sub-layer.}
A separate probe records the size of each sub-layer's actual change to the residual state,
\begin{equation}
    \rho_l=\frac{\mathrm{RMS}(\mathbf{x}_{l+1}-\mathbf{x}_l)}{\mathrm{RMS}(\mathbf{x}_l)}.
\label{eq:rho}
\end{equation}
Both RMS values are computed over the $n\times C$ state in fp32. By Equation~\ref{eq:recur}, the change is $\mathbf{D}_l+\mathbf{W}_l$, where $\mathbf{D}_l=(\mathbf{M}_l-\mathbf{I})\mathbf{x}_l$ is the change to the carried state and $\mathbf{W}_l=\mathbf{H}^{\mathrm{post}\top}_l\mathbf{v}_l$ is the new write. On unmodified iHC, $\mathbf{D}_l=\mathbf{0}$ by construction, making $\rho_l$ a pure write-to-input ratio. Elsewhere it includes both terms and their alignment through the cross term in $\lVert\mathbf{D}_l+\mathbf{W}_l\rVert_F^2$. Thus $\rho_l$ measures total local revision, not the magnitude of the branch write in isolation.

Reported values are medians over layers $1,\ldots,L-2$, denoted $\tilde{\rho}$, from single-microbatch snapshots on A1B. Table~\ref{tab:diag80} reports attention. MLP medians at $52.43$B are $0.144$, $0.195$, $0.177$, and $0.180$ for iHC, \GDHCi{}, mHC, and \GDHCm{}, respectively; at $83.89$B they are $0.150$, $0.217$, $0.181$, and $0.201$. Both bases show larger median net changes under GDHC, with a smaller separation on mHC and less consistent MLP depth trends.

\paragraph{Common-mode split.}
The same monitor pass records the decomposition of the state entering each sub-layer. With $\mathbf{x}_l$ reshaped to $n\times C$,
\begin{equation}
    \mathbf{x}_l=\mathbf{1}\bar{\mathbf{x}}_l+\mathbf{x}_l^\perp,
    \qquad \bar{\mathbf{x}}_l=\tfrac{1}{n}\mathbf{1}^\top\mathbf{x}_l,
    \qquad \mathbf{1}^\top\mathbf{x}_l^\perp=\mathbf{0}.
\label{eq:cm_split}
\end{equation}
The terms are orthogonal, giving $\lVert\mathbf{x}_l\rVert_F^2=n\lVert\bar{\mathbf{x}}_l\rVert_2^2+\lVert\mathbf{x}_l^\perp\rVert_F^2$. Measurements report the per-element RMS of each term and the common-mode energy share $n\lVert\bar{\mathbf{x}}_l\rVert_2^2/\lVert\mathbf{x}_l\rVert_F^2$, computed per token in fp32 and then averaged over tokens. As with the activation profiles, the embedding-facing layer $d=0$, which replicates one vector across streams, is omitted. The split is reported for A1B.

\begin{table}[htbp]
\centering
\caption{\textbf{GDHC flattens common-mode growth, with base-dependent mean RMS.} A1B attention at step $50.00$K. Growth compares the last and first included layers; the ratio divides common-mode growth by remainder growth. The mean columns average over layers $1,\ldots,L-1$; $1/n=0.25$ is the isotropic reference for the energy share. Shading identifies GDHC.}
\label{tab:commonmode}
\small
\setlength{\tabcolsep}{3.6pt}
\begin{tabular}{lrrrrrrrrr}
\toprule
& \multicolumn{3}{c}{\thd{Common-mode RMS}} & \multicolumn{3}{c}{\thd{Growth over depth}} & \multicolumn{3}{c}{\thd{Common-mode share}} \\
\cmidrule(lr){2-4}\cmidrule(lr){5-7}\cmidrule(lr){8-10}
\subhead{Run} & \multicolumn{1}{c}{\subhead{$d{=}1$}} & \multicolumn{1}{c}{\subhead{$d{=}L{-}1$}} & \multicolumn{1}{c}{\subhead{mean}} & \multicolumn{1}{c}{\subhead{common}} & \multicolumn{1}{c}{\subhead{rem.}} & \multicolumn{1}{c}{\subhead{ratio}} & \multicolumn{1}{c}{\subhead{mean}} & \multicolumn{1}{c}{\subhead{$d{=}L{-}1$}} & \multicolumn{1}{c}{\subhead{$r_{\mathrm{depth}}$}} \\
\midrule
iHC & $1.25$ & $16.71$ & $6.88$ & $13.40$ & $8.44$ & $1.59$ & $0.596$ & $0.636$ & $+0.71$ \\
mHC & $1.13$ & $14.83$ & $5.40$ & $13.09$ & $4.79$ & $2.73$ & $0.555$ & $0.721$ & $+0.87$ \\
\rowcolor{pcoolL} \textbf{\GDHCi} & $6.10$ & $6.38$ & $5.67$ & $1.05$ & $1.11$ & $0.94$ & $0.574$ & $0.554$ & $+0.01$ \\
\rowcolor{pwarmL} \textbf{\GDHCm} & $13.82$ & $5.26$ & $6.53$ & $0.38$ & $0.31$ & $1.23$ & $0.614$ & $0.717$ & $+0.40$ \\
\bottomrule
\end{tabular}
\end{table}

\subsection{The same two diagnostics on the identity base}
\label{app:ihcobs}

\begin{figure}[htbp]
\centering
\includegraphics[width=0.95\textwidth]{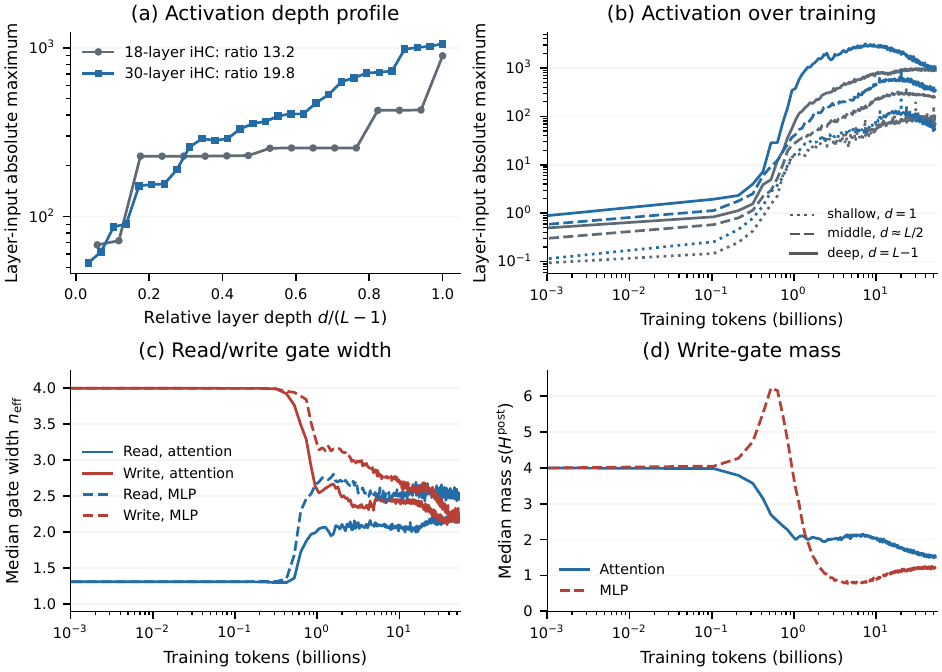}
\caption{\textbf{Activation growth and gate adaptation also occur on iHC.} (a) Activation maxima across depth at step $50.00$K. (b) Shallow, middle, and deep maxima over training; grey denotes A500M and blue A1B. (c--d) A1B gate widths and write-gate mass, corresponding to Figure~\ref{fig:gate}.}
\label{fig:carrier_ihc}
\end{figure}

Figure~\ref{fig:carrier_ihc} shows both effects on iHC. Its identity mixer is implicit, so there is no logged transfer statistic for comparison with Figure~\ref{fig:carrier}(a).

At step $50.00$K, layer-input maxima rise from $68.0$ to $896$ in A500M and from $53.25$ to $1056$ in A1B, giving depth ratios of $13.2$ and $19.8$. Both exceed the corresponding mHC ratios. During training, maxima rise early and subsequently decline while retaining the shallow-to-deep ordering in the logged trajectories.

A1B attention read width rises from $1.31$ to $2.14$, write width falls from $4.00$ to $2.18$, and write mass falls from $4.00$ to $1.53$. The respective MLP endpoints are $2.48$, $2.26$, and $1.24$.

\subsection{Can initialization account for gate adaptation?}
\label{app:init}

In one exploratory run, we shifted the initial read bias toward its later allocation without adding retention controls. At $12.89$K steps, training loss was $0.0015$ above the mHC and iHC references.

\Needspace{8\baselineskip}
\subsection{A1B configurations and loss trajectory}
\label{app:a1b}

Both A1B GDHC runs use stride $5$ (Section~\ref{sec:exp:ablation}) and initial decay and erase biases of $6$ and $-6$.

Table~\ref{tab:a1b} tracks both pairs at six checkpoints. Step labels are rounded to the nearest $0.01$K. The logged steps are $12{,}501$, $25{,}001$, $37{,}501$, $50{,}001$, $60{,}001$, and $80{,}001$. For DDL, we likewise use the training loss logged at step $50{,}001$.

\begin{table}[htbp]
\centering
\caption{\textbf{GDHC lowers A1B training loss at all six checkpoints.} Values are EMA($0.99$) cross-entropy; $\Delta$ uses unrounded values and is negative when GDHC improves. Shaded checkpoints match the downstream budgets in Table~\ref{tab:main}.}
\label{tab:a1b}
\small
\setlength{\tabcolsep}{5pt}
\begin{tabular}{rrrrr@{\hspace{1.8em}}rrr}
\toprule
&  & \multicolumn{3}{c}{\thd{identity base}} & \multicolumn{3}{c}{\thd{doubly stochastic base}} \\
\cmidrule(lr){3-5}\cmidrule(lr){6-8}
\multicolumn{1}{c}{\subhead{Step}} & \multicolumn{1}{c}{\subhead{Tokens}} & \multicolumn{1}{c}{\subhead{iHC}} & \multicolumn{1}{c}{\subhead{\GDHCi}} & \multicolumn{1}{c}{\subhead{$\Delta$}} & \multicolumn{1}{c}{\subhead{mHC}} & \multicolumn{1}{c}{\subhead{\GDHCm}} & \multicolumn{1}{c}{\subhead{$\Delta$}} \\
\midrule
$12.50$K & $13.11$B & $1.8121$ & $\mathbf{1.8094}$ & $-0.0027$ & $1.8129$ & $\mathbf{1.8083}$ & $-0.0046$ \\
$25.00$K & $26.22$B & $1.7441$ & $\mathbf{1.7406}$ & $-0.0035$ & $1.7453$ & $\mathbf{1.7406}$ & $-0.0047$ \\
$37.50$K & $39.32$B & $1.7205$ & $\mathbf{1.7175}$ & $-0.0030$ & $1.7246$ & $\mathbf{1.7176}$ & $-0.0070$ \\
\rowcolor{Slate!8} $50.00$K & $52.43$B & $1.7084$ & $\mathbf{1.7040}$ & $-0.0044$ & $1.7102$ & $\mathbf{1.7059}$ & $-0.0043$ \\
$60.00$K & $62.92$B & $1.7054$ & $\mathbf{1.7008}$ & $-0.0046$ & $1.7073$ & $\mathbf{1.7035}$ & $-0.0038$ \\
\rowcolor{Slate!8} $80.00$K & $83.89$B & $1.6881$ & $\mathbf{1.6834}$ & $-0.0047$ & $1.6901$ & $\mathbf{1.6886}$ & $-0.0014$ \\
\bottomrule
\end{tabular}
\end{table}

The iHC gap widens from $-0.0027$ to $-0.0047$. The mHC gap reaches $-0.0070$ at $39.32$B tokens and narrows to $-0.0014$. The per-step standard deviation of $0.0013$ describes raw differences within a trajectory (Appendix~\ref{app:noise}).

\begin{table}[htbp]
\centering
\caption{\textbf{Activation and update profiles remain distinct at both A1B checkpoints.} $R=A_{L-1}/A_1$ summarizes activation maxima. Read width, write mass, and $\tilde{\rho}$ are attention-layer medians; $r^{\mathrm{mass}}_{\mathrm{depth}}$ and $r^\rho_{\mathrm{depth}}$ are the depth correlations of write mass and net state change. Gate/update summaries use layers $1$--$28$. Equation~\ref{eq:rho} defines net state change; Appendix~\ref{app:impl} gives sampling details.}
\label{tab:diag80}
\small
\setlength{\tabcolsep}{4.2pt}
\begin{tabular}{lrrrrrrrr}
\toprule
& \multicolumn{3}{c}{\thd{Activation}} & \multicolumn{3}{c}{\thd{Attention gates}} & \multicolumn{2}{c}{\thd{Net state change}} \\
\cmidrule(lr){2-4}\cmidrule(lr){5-7}\cmidrule(lr){8-9}
\subhead{Method} & \multicolumn{1}{c}{\subhead{$A_1$}} & \multicolumn{1}{c}{\subhead{$A_{L-1}$}} & \multicolumn{1}{c}{\subhead{$R$}} & \multicolumn{1}{c}{\subhead{Read width}} & \multicolumn{1}{c}{\subhead{Write mass}} & \multicolumn{1}{c}{\subhead{$r^{\mathrm{mass}}_{\mathrm{depth}}$}} & \multicolumn{1}{c}{\subhead{$\tilde{\rho}$}} & \multicolumn{1}{c}{\subhead{$r^{\rho}_{\mathrm{depth}}$}} \\
\midrule
\multicolumn{9}{l}{\thd{52.43B tokens} \subhead{(step 50.00K)}} \\
iHC & $53.25$ & $1056$ & $19.83$ & $2.14$ & $1.53$ & $+0.93$ & $0.147$ & $+0.12$ \\
mHC & $59.0$ & $812$ & $13.76$ & $2.13$ & $1.24$ & $+0.88$ & $0.200$ & $-0.02$ \\
\rowcolor{pcoolL} \textbf{\GDHCi} & $160$ & $370$ & $2.31$ & $2.98$ & $2.02$ & $-0.35$ & $0.289$ & $-0.76$ \\
\rowcolor{pwarmL} \textbf{\GDHCm} & $246$ & $366$ & $1.49$ & $2.87$ & $2.03$ & $-0.87$ & $0.273$ & $-0.73$ \\
\addlinespace[3pt]
\multicolumn{9}{l}{\thd{83.89B tokens} \subhead{(step 80.00K)}} \\
iHC & $51.25$ & $780$ & $15.22$ & $2.19$ & $1.46$ & $+0.93$ & $0.162$ & $+0.17$ \\
mHC & $39.5$ & $736$ & $18.63$ & $2.08$ & $1.08$ & $+0.89$ & $0.205$ & $0.00$ \\
\rowcolor{pcoolL} \textbf{\GDHCi} & $146$ & $246$ & $1.68$ & $3.00$ & $1.75$ & $-0.32$ & $0.319$ & $-0.71$ \\
\rowcolor{pwarmL} \textbf{\GDHCm} & $248$ & $416$ & $1.68$ & $2.91$ & $1.85$ & $-0.88$ & $0.299$ & $-0.72$ \\
\bottomrule
\end{tabular}
\end{table}

A500M and A1B differ in both depth ($18$ versus $30$ layers) and attention heads ($8$ versus $16$), so their comparison does not isolate depth. Table~\ref{tab:config} records the shared geometry, MoE widths, and optimization settings.

\subsection{Downstream tasks and evaluation protocol}
\label{app:downstream}

Table~\ref{tab:main} reports every task individually. Exams comprise CMMLU~\citep{li2023cmmlu}, MMLU~\citep{hendrycks2021mmlu}, MMLU-Redux~\citep{gema2024mmluredux}, and MMLU-Pro~\citep{wang2024mmlupro}. Knowledge comprises HotpotQA~\citep{yang2018hotpotqa}, PopQA~\citep{mallen2023popqa}, and Chinese SimpleQA~\citep{he2024chinesesimpleqa}. GPQA forms the science group~\citep{rein2024gpqa}; WinoGrande~\citep{sakaguchi2020winogrande} and BBH~\citep{suzgun2023bbh} form the reasoning group. All scores are percentages. Overall weights each task equally, rather than weighting the four groups equally.

The exams, WinoGrande, and BBH use five-shot prompts without chain-of-thought, GPQA uses ten-shot prompts without chain-of-thought, and the three open-ended knowledge tasks use ten-shot prompts with chain-of-thought and LLM-judge scoring. The judge is DeepSeek-V4-Flash~\citep{deepseek2026v4}, applied identically to every configuration.

All models are evaluated on the same fixed test sets with near-greedy decoding (temperature and top-$p$ both $10^{-6}$) and task-specific stop sequences. Output limits are $2$ tokens for CMMLU, MMLU, MMLU-Redux, and WinoGrande; $6$ for GPQA; $11$ for MMLU-Pro and BBH; $65$ for HotpotQA and Chinese SimpleQA; and $101$ for PopQA. The judge runs at temperature $10^{-6}$ with the SimpleQA grading instruction~\citep{wei2024simpleqa}, in its Chinese version for Chinese SimpleQA, and labels each answer correct, incorrect, or not attempted. Knowledge scores use the SimpleQA F-score, the harmonic mean of overall accuracy and accuracy on attempted questions. Exams, GPQA, BBH, and Chinese SimpleQA take unweighted means over their subjects, categories, domains, or subtasks, and WinoGrande uses accuracy.

\subsection{Interpreting small training-loss differences}
\label{app:noise}

Training-loss improvements (Appendix~\ref{app:a1b}) are a few thousandths of a nat, while the late-training single-step loss standard deviation is approximately $0.09$. Pairing the data order helps because the two losses move together: over a $100$-step window the paired losses have Pearson $r=0.9999$, with per-step difference standard deviations of $0.0013$ for A1B and $0.0016$ for the A500M sweep. These quantities describe variation within a pair of training trajectories, not uncertainty across independent runs.

Under independent white noise, an EMA with new-sample weight $\alpha=0.01$ would reduce standard deviation by $\sqrt{\alpha/(2-\alpha)}\approx0.071$. Training losses are temporally correlated, so this calculation does not provide a confidence interval. In one dense-placement comparison, the smoothed differences are $-0.0030$, $-0.0032$, and $-0.0029$ at steps $33.50$K, $34.00$K, and $34.50$K. Their local spread illustrates why differences of a few ten-thousandths should not be interpreted as established improvements. A repeated A500M mHC run with an identical configuration gives $1.771352$ against $1.770078$ at step $50.00$K, a difference of $0.0013$ in log loss and about $0.0075$ in PPL. The two executions ran on different clusters; their held-out losses differ by $0.0014$, and over $10$K--$34$K steps their smoothed training losses, compared every $500$ steps, differ by a median of $0.0002$ and at most $0.0010$. A same-seed rerun of A500M \GDHCi{} ($s=5$) on another cluster gives a median of $0.0005$ and a maximum of $0.0010$ over the same window. Appendix~\ref{app:bootstrap} separates this execution variation from evaluation-sample and seed variation.

\subsection{Diagnostic effects of decay and erasure}
\label{app:mech}

\begin{figure}[!htb]
\centering
\includegraphics[width=0.48\textwidth]{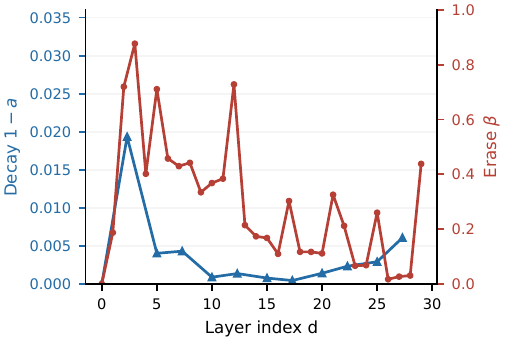}
\caption{\textbf{Mild decay accompanies stronger directional erase gates.} A1B \GDHCm{} at step $50.00$K: triangles show $1-a$ at the sub-layers that carry a decay head (left axis), and circles show attention $\beta$ (right axis). Attention and MLP decay positions are offset horizontally.}
\label{fig:gatemeans}
\end{figure}

Figure~\ref{fig:gatemeans} shows the learned controls for A1B \GDHCm{} at step $50.00$K. Decay remains mild at most decay-carrying sub-layers, with $1-a<0.02$, while the largest layer-mean attention erase gate is about $0.88$. The two scales distinguish global attenuation from the strength assigned to the selected direction; realized energy removal additionally depends on key--state alignment (Equation~\ref{eq:erase_energy}).

\begin{figure}[!htb]
\centering
\includegraphics[width=0.95\textwidth]{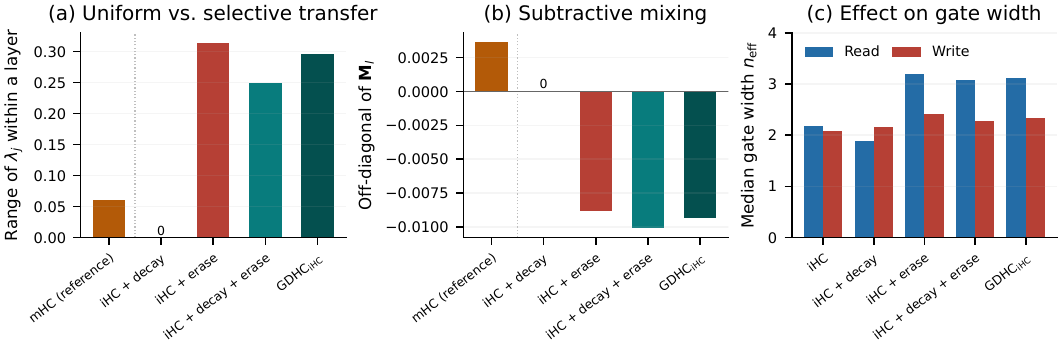}
\caption{\textbf{Decay is uniform; erasure changes transfer by direction.} A500M attention snapshots at step $50.00$K ($52.43$B tokens), medians over interior layers $d=1,\ldots,16$: (a) the within-layer range $\max_j\lambda_j-\min_j\lambda_j$ of the four signed transfer-column sums of $\mathbf{M}_l$, (b) the median of the twelve off-diagonal entries of $\mathbf{M}_l$, and (c) identity-base read/write widths. The decay-only identity is zero in (a) and (b) by construction. Every ${+}$ variant sits on the identity base; mHC uses the other base and enters as a reference point, set off by the dotted rule. Plain iHC materializes no mixing matrix and so appears only in (c). Variant names follow Table~\ref{tab:a500m}.}
\label{fig:mech}
\end{figure}

A500M diagnostic snapshots distinguish the controls in Figure~\ref{fig:mech}. On the identity base, scalar decay yields $\mathbf{M}_l=a_l\mathbf{I}$, with equal transfer-column sums and zero off-diagonal entries. Erasure introduces column-sum variation and negative off-diagonal entries; these effects also appear when the controls are combined. For positive write gates, the identity-base off-diagonal entries are $-a_l\beta_l k_i k_j\leq0$. Gate widths differ across settings. Here $\lambda_j$ denotes a signed transfer-column sum, not an eigenvalue.

The logged $4\times4$ matrix is read after the Sinkhorn projection, the erase composition, and the decay scaling, so it is the effective transition rather than the base mixer. Token averages come first, then the per-layer statistic, then the median over $d=1,\ldots,16$. The paper's two transfer statistics read different axes of that matrix: the projection's last step normalizes the axis $g_d$ reads in Figure~\ref{fig:carrier}(a), which stays near one up to the denominator offset and rounding, whereas stream-average preservation is the transpose condition $\mathbf{1}^\top\mathbf{B}_l=\mathbf{1}^\top$ that a fixed $20$ iterations meet only approximately. On mHC the $\lambda_j$ have median $1.002$ and a within-layer range of $0.060$, the quantity Figure~\ref{fig:mech}(a) reports.

\subsection{Comparing the two controls}
\label{app:components}

Table~\ref{tab:components} compares four A500M configurations per base at $50.00$K steps with the same seed, data order, and schedule. 

\begin{table}[!htb]
\centering
\caption{\textbf{The combined configurations have the lowest observed PPL at dense placement.} A500M iHC and mHC training PPL at $52.43$B tokens with dense decay where enabled. $\Delta$ is relative to the base, using the two-run mean for mHC as in Table~\ref{tab:a500m}. Additional $\Delta$ is the PPL of the joint configuration minus that of the indicated single-control run.}
\label{tab:components}
\small
\setlength{\tabcolsep}{6pt}
\begin{tabular}{lrrr@{\hspace{1.8em}}rrr}
\toprule
& \multicolumn{3}{c}{\thd{identity base}} & \multicolumn{3}{c}{\thd{doubly stochastic base}} \\
\cmidrule(lr){2-4}\cmidrule(lr){5-7}
\subhead{Variant} & \multicolumn{1}{c}{\subhead{PPL}} & \multicolumn{1}{c}{\subhead{$\Delta$}} & \multicolumn{1}{c}{\subhead{Additional $\Delta$}} & \multicolumn{1}{c}{\subhead{PPL}} & \multicolumn{1}{c}{\subhead{$\Delta$}} & \multicolumn{1}{c}{\subhead{Additional $\Delta$}} \\
\midrule
Base & $5.876$ & \multicolumn{1}{c}{---} & \multicolumn{1}{c}{---} & $5.875$ & \multicolumn{1}{c}{---} & \multicolumn{1}{c}{---} \\
\quad ${+}$ decay only & $5.863$ & $-0.013$ & $-0.007$ & $5.861$ & $-0.014$ & $-0.011$ \\
\quad ${+}$ erase only & $5.860$ & $-0.016$ & $-0.004$ & $5.856$ & $-0.019$ & $-0.006$ \\
\rowcolor{pcoolL} \quad \textbf{${+}$ decay ${+}$ erase} & $\mathbf{5.856}$ & $\mathbf{-0.020}$ & \multicolumn{1}{c}{---} & \cellcolor{pwarmL}$\mathbf{5.850}$ & \cellcolor{pwarmL}$\mathbf{-0.025}$ & \multicolumn{1}{c}{\cellcolor{pwarmL}---} \\
\bottomrule
\end{tabular}
\end{table}

On iHC, each control lowers PPL on its own, and their combination improves by $0.007$ over decay alone and $0.004$ over erasure alone. Erasure gives the larger individual gain in this setting. The observed joint reduction of $0.020$ is smaller than the sum of the individual reductions ($0.029$). The mHC erase-only run shows the same pattern: erasure alone lowers PPL by $0.019$, more than decay alone ($0.014$), the combination improves on them by $0.006$ and $0.011$, and the joint reduction of $0.025$ is below their sum ($0.033$). In log loss, the dense combination improves on erase-only by $0.0007$ on iHC and $0.0010$ on mHC and on decay-only by $0.0013$ and $0.0019$; with $s=5$, GDHC improves on erase-only by $0.0008$ and $0.0024$ and on decay-only by $0.0014$ and $0.0033$.

\subsection{What the DDL control adapts}
\label{app:ddl}

For the DDL comparison in Section~\ref{sec:exp:main}, our adapted Deep Delta Learning~\citep{zhang2026ddl} control follows that paper's expanded residual state instantiation of the Delta-Res block, carrying $d_v=4$ value channels rather than the scalar value limit $d_v=1$, with $\beta_{\max}=2$, $\beta$ initialized at $1$, and a zero-initialized $\beta$ head so that the initial erase strength is token independent. In the terminology of DDL v5, this is DDL-TC without embedding convolution (EC), with sigmoid-bounded target values. Its token-axis compressor (TC) forms each sub-layer input from the expanded state through a depthwise causal convolution over tokens followed by a learned read across value channels. We train it with the reference convolution width $4$ and with width $1$, which removes token-history mixing from the compressor and keeps the readout position-wise, as in the HC models; the width is the length of the convolution over tokens, not the number of residual streams. Both runs use the reference initialization of the compressor and train to $52.43$B tokens. Model width, depth, expert configuration, sequence length, seed, and data order match the other A1B runs, as do the learning-rate schedule and the optimizer groups, with the DDL parameters on AdamW like the GDHC heads. The residual interfaces differ in their readout, rank-one edit, and coupling between erase and write strengths.

\begin{samepage}
GDHC carries $n=4$ residual streams and composes its stream-space erase key $\mathbf{k}_l\in\mathbb{R}^{n}$ with the base mixer. DDL instead expands each hidden feature into $d_v=4$ value channels. Its state $\mathbf{X}_l\in\mathbb{R}^{C\times d_v}$ is edited along a unit feature-space key $\mathbf{k}\in\mathbb{R}^{C}$:
$\mathbf{X}_{l+1}=(\mathbf{I}-\beta\mathbf{k}\mathbf{k}^\top)\mathbf{X}_l+\beta\mathbf{k}\mathbf{v}^\top
=\mathbf{X}_l+\beta\mathbf{k}(\mathbf{v}^\top-\mathbf{k}^\top\mathbf{X}_l)$,
where $\mathbf{v}\in\mathbb{R}^{d_v}$. Both designs therefore carry $4C$ residual values per token, but edit different axes.
\par\end{samepage}

The DDL control uses $\beta=2\sigma(\cdot)\in(0,2)$. The old-state operator tends to the identity as $\beta\to0$, an orthogonal projection as $\beta\to1$, and a Householder reflection as $\beta\to2$. DDL ties erasure and writing through $\beta$. GDHC parameterizes decay, erase, and write strengths separately. We match training tokens and backbone settings. The readouts, parameter counts, and compute can differ, so the comparison cannot isolate the editing axis.

\begin{table}[!htb]
\centering
\caption{\textbf{Both GDHC variants have lower training loss than either DDL-TC run.} A1B EMA($0.99$) training loss at step $50.00$K ($52.43$B tokens). The HC values match Table~\ref{tab:a1b}.}
\label{tab:ddl}
\small
\begin{tabular}{lc}
\toprule
\thd{Model} & \thd{Training loss} \\
\midrule
iHC & $1.7084$ \\
\rowcolor{pcoolL} \textbf{\GDHCi} & $\mathbf{1.7040}$ \\
mHC & $1.7102$ \\
\rowcolor{pwarmL} \textbf{\GDHCm} & $1.7059$ \\
DDL-TC without EC, width $4$ & $1.7152$ \\
DDL-TC without EC, width $1$ & $1.7209$ \\
\bottomrule
\end{tabular}
\end{table}

Increasing the convolution width from $1$ to $4$ lowers DDL's loss by $0.0057$, so the reference token convolution helps in this configuration. It is a general component, separate from the delta update, that could also be added to HC-based models. All four multi-stream configurations remain below both DDL runs, and the two GDHC variants are below width $4$ by $0.0112$ and $0.0093$ (Table~\ref{tab:ddl}). Width-$1$ TC and the channel-axis compressor (CC) of DDL v5 both read the current token but differ in parameterization and initialization, so we do not treat them as interchangeable. We evaluate neither CC nor EC. The comparison covers two DDL-TC configurations at one budget.

\subsection{Per-stream decay and a wider erase range}
\label{app:neg}

For per-stream decay, the scalar $a_l$ becomes $\mathbf{A}_l=\mathrm{diag}(a_{l,1},\ldots,a_{l,n})$ and the transition is $\mathbf{M}_l=\mathbf{E}_l\mathbf{B}_l\mathbf{A}_l$, so each stream is attenuated on the way in, before mixing and erasure. The order matters when decay varies across streams; scalar decay hides it, since $\mathbf{A}_l=a_l\mathbf{I}$ commutes and recovers Equation~\ref{eq:gdhc_transition}.

\begin{table}[!htb]
\centering
\caption{\textbf{Per-stream decay and a wider erase range show no resolved PPL gain.} A500M mHC at step $50.00$K; the mHC entry and the $\Delta$ column follow Table~\ref{tab:a500m}. $R_{\mathrm{end}}=A_{L-1}/A_1$, $R_{\mathrm{peak}}=\max_{d\geq1}A_d/A_1$; $Q_a$ multiplies logged decay means and is not an operator bound. The $0.001$ spread among the three variants is smaller than the $0.0075$ difference between the two mHC executions.}
\label{tab:neg}
\small
\begin{tabular}{lccccc}
\toprule
\thd{Variant} & \thd{PPL} & \thd{$\Delta$ PPL} & \thd{$R_{\mathrm{end}}$} & \thd{$R_{\mathrm{peak}}$} & \thd{$Q_a$} \\
\midrule
mHC & $5.875\pm0.005$ & --- & $6.08$ & $6.08$ & $1.0000$\\
\rowcolor{pwarmL} \textbf{\GDHCm}, scalar decay, $s=5$ & $5.842$ & $-0.033$ & $0.43$ & $1.08$ & $0.9723$\\
\quad per-stream decay & $5.841$ & $-0.034$ & $0.52$ & $1.07$ & $0.3603$\\
\quad per-stream decay, $\beta_{\max}=2$ & $5.841$ & $-0.034$ & $0.61$ & $1.10$ & $0.3635$\\
\bottomrule
\end{tabular}
\end{table}

Replacing scalar decay with per-stream decay changes reported PPL from $5.842$ to $5.841$ (approximately $0.00017$ in log loss); widening $\beta_{\max}$ from $1$ to $2$ within the per-stream setting leaves PPL unchanged at the displayed precision. The latter run has a higher endpoint activation ratio ($0.61$ versus $0.52$) and peak ratio ($1.10$ versus $1.07$). These comparisons do not establish a benefit from per-stream decay or the wider range, so scalar decay with $\beta_{\max}=1$ remains the default. The different $Q_a$ values summarize logged decay means; for per-stream decay their product is neither a token-wise product nor a bound on the product of transition operators.

For $1<\beta\leq2$, the conditioned erase operator $\mathbf{E}_l$ has a negative eigenvalue $1-\beta$ along the unit key, reflecting rather than attenuating that direction at $\beta=2$; for an exact base with per-stream decay, $\lVert\mathbf{E}_l\mathbf{B}_l\mathbf{A}_l\rVert_2\leq\max_j a_{l,j}$ by submultiplicativity. This is the regime that extends state-tracking expressivity in linear recurrences~\citep{grazzi2025unlocking}.

\Needspace{17\baselineskip}
\subsection{A qualitative snapshot from DeepSeek-V4-Flash}
\label{app:flow}

\begin{figure}[H]
\centering
\includegraphics[width=\textwidth]{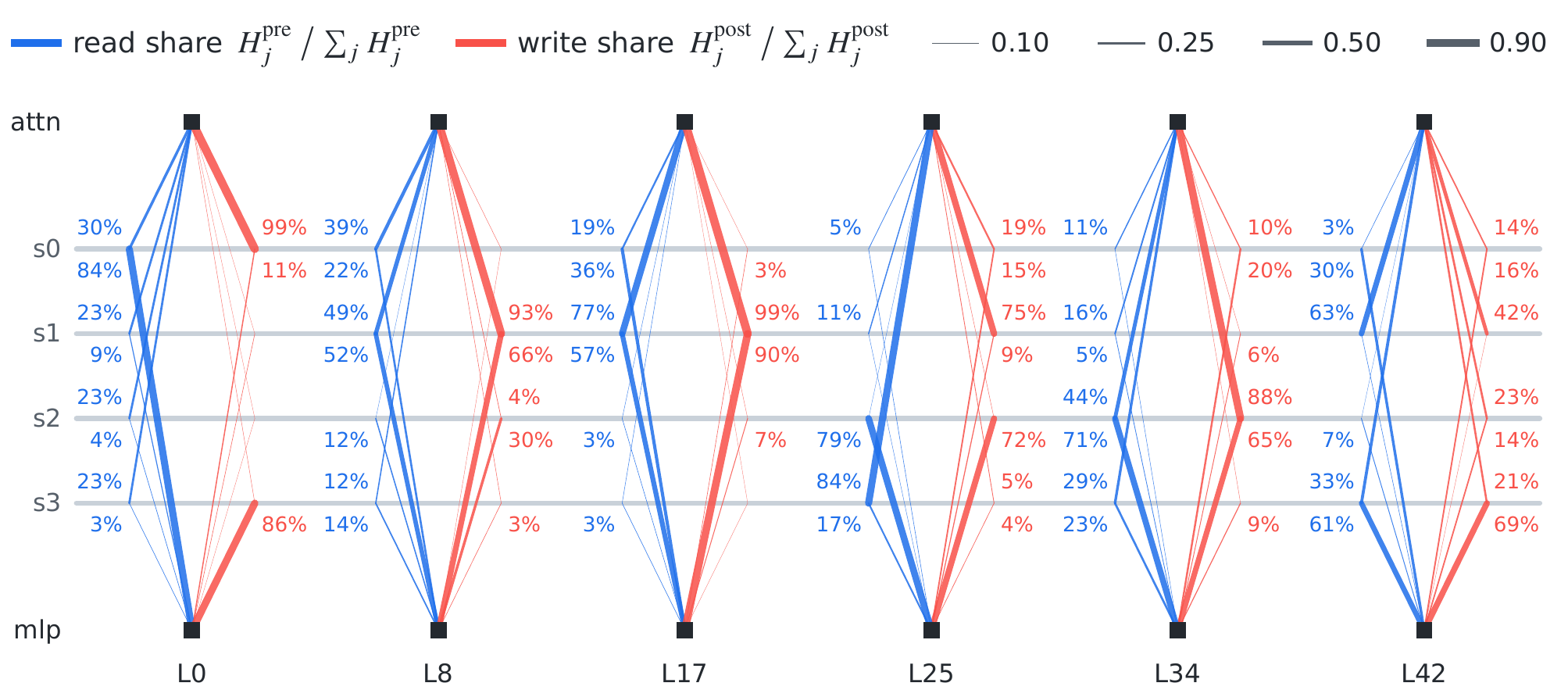}
\caption{\textbf{Read/write allocation in DeepSeek-V4-Flash.} Six layers from the $43$-layer mHC checkpoint show attention (top) and MLP (bottom). Blue and red edges denote normalized read and write shares, taken from the realized gates of one monitored forward pass. Shares below $3\%$ are unlabeled; normalization is local to each node.}
\label{fig:flow}
\end{figure}

Figure~\ref{fig:flow} compares gate allocation in the released $43$-layer DeepSeek-V4-Flash mHC checkpoint \citep{deepseek2026v4}. We record the input-dependent gates $\mathbf{H}^{\mathrm{pre}}_l$ and $\mathbf{H}^{\mathrm{post}}_l$ on one forward pass, average each element over tokens and devices, and normalize shares within each node. One batch supports a qualitative reading only. Reads usually distribute weight across several streams, while some writes assign more than $90\%$ of their gate mass to one stream. This snapshot complements the training trajectories in Section~\ref{sec:obs:gate}.

\subsection{Held-out loss}
\label{app:heldout}
Held-out loss uses fixed validation data from five domains: general knowledge, code, STEM, mathematics, and multilingual text. Each domain contains $8{,}192$ sequences of $8{,}192$ tokens, about $67$M tokens, and every checkpoint is evaluated on the same sequences. The overall loss is $L=\sum_{d=1}^{5}w_dL_d$, where $L_d$ is the loss on domain $d$ and the normalized weights are $\mathbf{w}=(4,18,7,7,2)/38$ in the order listed. Evaluating one A500M checkpoint in two separate jobs gives identical losses.

\begin{table}[!htb]
\centering
\caption{\textbf{GDHC lowers A1B held-out loss on both bases at both budgets.} Differences are GDHC minus the matched base; the training difference uses the EMA at the same checkpoint (Table~\ref{tab:a1b}).}
\label{tab:heldout}
\small
\setlength{\tabcolsep}{4.5pt}
\begin{tabular}{lrrrrcr}
\toprule
\thd{Base} & \multicolumn{1}{c}{\thd{Tokens}} & \multicolumn{1}{c}{\thd{Base loss}} & \multicolumn{1}{c}{\thd{GDHC loss}} & \multicolumn{1}{c}{\thd{Held-out $\Delta$}} & \thd{Improved domains} & \multicolumn{1}{c}{\thd{Training $\Delta$}} \\
\midrule
iHC & $52.43$B & $1.5415$ & \cellcolor{pcoolL}$\mathbf{1.5384}$ & $-0.0031$ & $5/5$ & $-0.0044$ \\
iHC & $83.89$B & $1.5229$ & \cellcolor{pcoolL}$\mathbf{1.5193}$ & $-0.0036$ & $5/5$ & $-0.0047$ \\
mHC & $52.43$B & $1.5437$ & \cellcolor{pwarmL}$\mathbf{1.5388}$ & $-0.0049$ & $5/5$ & $-0.0043$ \\
mHC & $83.89$B & $1.5245$ & \cellcolor{pwarmL}$\mathbf{1.5233}$ & $-0.0012$ & $5/5$ & $-0.0014$ \\
\bottomrule
\end{tabular}
\end{table}

Table~\ref{tab:heldout} reports the A1B pairs at the two budgets of Table~\ref{tab:main}. GDHC lowers held-out loss on both bases at both budgets, with reductions in all five domains; at the later mHC checkpoint, the $0.0014$ training-loss difference is accompanied by a $0.0012$ held-out reduction. The seven A500M variants with validation measurements (Tables~\ref{tab:a500m} and~\ref{tab:components}) likewise improve held-out loss over their respective bases in every domain, and within each base the held-out ranking matches the training-loss ranking, apart from a near-tie between the two iHC configurations that combine decay and erasure. The added mHC erase-only run is compared by training loss.

\subsection{Paired-bootstrap intervals and sources of variation}
\label{app:bootstrap}
We draw $10{,}000$ paired bootstrap replicates for each GDHC--base pair in Table~\ref{tab:main}. Within each task, a replicate resamples the evaluation examples with replacement, using the same sampled indices for both models and resampling within subjects for subject-averaged tasks; it then recomputes the task metrics and their unweighted ten-task mean difference. These intervals quantify evaluation-sample uncertainty for fixed checkpoints, while seed variation is measured separately (Appendix~\ref{app:seeds}). Table~\ref{tab:bootstrap} lists the per-task intervals, and Table~\ref{tab:variation} compares the measured sources of variation.

\begin{table}[!htb]
\centering
\caption{\textbf{Paired-bootstrap intervals for the downstream differences.} GDHC minus its base in points, with $95\%$ percentile intervals from $10{,}000$ paired resamples. Point estimates are the differences in Table~\ref{tab:main}; the intervals are computed from per-example results whose task scores reproduce Table~\ref{tab:main} to within $0.01$ points ($0.09$ for PopQA).}
\label{tab:bootstrap}
\fontsize{8.65}{10.25}\selectfont
\setlength{\tabcolsep}{3.5pt}
\begin{tabular}{lcccc}
\toprule
& \multicolumn{2}{c}{\thd{52.43B tokens}} & \multicolumn{2}{c}{\thd{83.89B tokens}} \\
\cmidrule(lr){2-3}\cmidrule(lr){4-5}
\subhead{Task} & \subhead{\GDHCi{} $-$ iHC} & \subhead{\GDHCm{} $-$ mHC} & \subhead{\GDHCi{} $-$ iHC} & \subhead{\GDHCm{} $-$ mHC} \\
\midrule
CMMLU & $+1.72$ $[+0.73,+2.71]$ & $+0.57$ $[-0.43,+1.53]$ & $+2.60$ $[+1.58,+3.61]$ & $+0.53$ $[-0.44,+1.50]$ \\
MMLU & $+3.54$ $[+2.52,+4.55]$ & $+0.39$ $[-0.66,+1.44]$ & $+2.65$ $[+1.63,+3.68]$ & $+0.11$ $[-0.88,+1.12]$ \\
MMLU-Redux & $+2.31$ $[+0.98,+3.64]$ & $+0.60$ $[-0.83,+2.04]$ & $+1.72$ $[+0.37,+3.03]$ & $+0.66$ $[-0.68,+2.01]$ \\
MMLU-Pro & $+0.43$ $[-0.36,+1.22]$ & $-0.13$ $[-0.97,+0.69]$ & $+0.99$ $[+0.13,+1.84]$ & $-0.58$ $[-1.36,+0.21]$ \\
HotpotQA & $+0.38$ $[-0.36,+1.11]$ & $-0.02$ $[-0.79,+0.75]$ & $+0.43$ $[-0.30,+1.16]$ & $+0.50$ $[-0.32,+1.36]$ \\
PopQA & $-0.21$ $[-0.50,+0.16]$ & $+0.07$ $[-0.23,+0.41]$ & $-1.04$ $[-1.43,-0.75]$ & $-0.94$ $[-1.28,-0.64]$ \\
Chinese SimpleQA & $-0.34$ $[-1.29,+0.60]$ & $+0.91$ $[-0.03,+1.86]$ & $+0.15$ $[-0.84,+1.15]$ & $+0.16$ $[-0.93,+1.22]$ \\
GPQA & $+3.06$ $[-1.99,+8.09]$ & $-0.62$ $[-6.01,+4.78]$ & $-0.60$ $[-6.11,+4.92]$ & $+1.43$ $[-3.95,+6.77]$ \\
WinoGrande & $+2.05$ $[-3.16,+7.10]$ & $-1.02$ $[-4.58,+2.53]$ & $+1.90$ $[-1.89,+5.76]$ & $-0.95$ $[-4.03,+2.13]$ \\
BBH & $+0.10$ $[-1.33,+1.52]$ & $+0.58$ $[-0.86,+1.99]$ & $-0.23$ $[-1.64,+1.15]$ & $+1.59$ $[+0.30,+2.90]$ \\
\midrule
Overall & $+1.30$ $[+0.54,+2.08]$ & $+0.13$ $[-0.57,+0.82]$ & $+0.86$ $[+0.12,+1.59]$ & $+0.25$ $[-0.44,+0.92]$ \\
\bottomrule
\end{tabular}
\end{table}

\begin{table}[!htb]
\centering
\caption{\textbf{Sources of variation and repeatability.} Loss differences are in nats and downstream differences in points.}
\label{tab:variation}
\small
\setlength{\tabcolsep}{4pt}
\begin{tabular}{>{\raggedright\arraybackslash}p{0.17\textwidth}>{\raggedright\arraybackslash}p{0.43\textwidth}>{\raggedright\arraybackslash}p{0.32\textwidth}}
\toprule
\thd{Source} & \thd{Measurement} & \thd{Result} \\
\midrule
Execution, same seed & A500M mHC on two clusters; training EMA every $500$ steps, held-out loss at $50$K & At $50$K: training $0.0013$, held-out $0.0014$; over $10$K--$34$K: median $0.0002$, max.\ $0.0010$ \\
Execution, same seed & A500M \GDHCi{} ($s=5$) rerun on another cluster; training EMA every $500$ steps & Over $10$K--$34$K: median $0.0005$, max.\ $0.0010$ \\
Evaluation sampling & Paired bootstrap of the Table~\ref{tab:main} examples; ten-task mean difference & Standard error $0.348$--$0.391$ points \\
Evaluation repeatability & One A500M checkpoint on the fixed validation data, evaluated in two jobs & Identical held-out losses \\
Training seed & A700M, three paired seeds of \GDHCi{} versus iHC (Appendix~\ref{app:seeds}) & Standard deviation of the paired held-out difference $0.0010$ \\
\bottomrule
\end{tabular}
\end{table}

\subsection{Independent seeds and the fixed-key control}
\label{app:seeds}
A700M is a separately configured four-stream MoE model with $0.71$B active parameters. Its training setup differs from that of A500M and A1B, and within each comparison only the residual connection differs; the comparisons below use a $23.5$B-token budget. Four configurations are evaluated on the held-out data of Appendix~\ref{app:heldout}: iHC, \GDHCi{}, erase-only iHC, and \GDHCi{} with the erase key fixed to $\mathbf{k}_l=\mathbf{1}/\sqrt{n}$. All four use the same three seeds, and the fixed- and write-tied-key variants use two additional seeds. Each seed fixes the initialization and data order, so the comparisons in Table~\ref{tab:seeds} are paired within a seed. All write gates are initialized to one, so the two keys coincide at initialization; only the write-tied key follows the write direction during training.

\begin{table}[!htb]
\centering
\caption{\textbf{\GDHCi{} has lower held-out loss than iHC in all three paired seeds.} A700M held-out loss differences at $23.5$B tokens, paired within each seed; negative values favor the first-named configuration. Seeds $1$--$5$ correspond to $42$--$46$. Means use all available unrounded differences.}
\label{tab:seeds}
\small
\setlength{\tabcolsep}{3.5pt}
\begin{tabular}{lrrrrrr}
\toprule
\thd{Difference} & \multicolumn{1}{c}{\thd{Seed 1}} & \multicolumn{1}{c}{\thd{Seed 2}} & \multicolumn{1}{c}{\thd{Seed 3}} & \multicolumn{1}{c}{\thd{Seed 4}} & \multicolumn{1}{c}{\thd{Seed 5}} & \multicolumn{1}{c}{\thd{Mean}} \\
\midrule
\GDHCi{} $-$ iHC & $-0.0024$ & $-0.0044$ & $-0.0031$ & \multicolumn{1}{c}{---} & \multicolumn{1}{c}{---} & $-0.0033$ \\
erase-only $-$ iHC & $-0.0024$ & $-0.0042$ & $-0.0016$ & \multicolumn{1}{c}{---} & \multicolumn{1}{c}{---} & $-0.0027$ \\
\GDHCi{} $-$ erase-only & $-0.000002$ & $-0.0002$ & $-0.0015$ & \multicolumn{1}{c}{---} & \multicolumn{1}{c}{---} & $-0.0006$ \\
fixed common-mode key $-$ \GDHCi{} & $+0.0014$ & $+0.0013$ & $-0.0009$ & $+0.0002$ & $+0.0020$ & $+0.0008$ \\
\bottomrule
\end{tabular}
\end{table}

\GDHCi{} lowers held-out loss relative to iHC in all three seeds and all five domains, by $0.0033\pm0.0010$ (mean $\pm$ sample standard deviation across seeds), and also reduces bits per byte. Relative to erasure alone, the full update lowers mean loss by $0.0006$. Most of that difference comes from seed $3$. The write-tied key gives lower held-out loss than the fixed common-mode key in four of five seeds, with a mean advantage of $0.0008$; this preliminary evidence favors write alignment while keeping the erase and write gate parameterization unchanged. In a matched A700M mHC comparison at seed $1$, \GDHCm{} lowers held-out loss by $0.0025$, with improvements in all five domains and in bits per byte.

\subsection{Measured training and decoding cost}
\label{app:cost}
\textbf{Training.} GDHC applies decay and erasure inside the existing stream-update kernel through the per-token $4\times4$ transition. The bf16 state is widened to fp32 only in registers, without an fp32 state copy or recomputation of the stream update. Each GDHC ($s=5$) model is compared with its four-stream A700M base from Appendix~\ref{app:seeds} under identical conditions. We use $32$ GPUs across four nodes ($8$ GPUs per node, $80$\,GB per GPU), bf16, sequence length $8{,}192$, and a global batch of $256$ sequences ($2.1$M tokens per step). Each GPU processes two sequences per microbatch, with $32$-way data parallelism, four gradient-accumulation steps, and eight-way expert parallelism, and both models of a pair use the same kernel implementations. Training step time is the median over steps $20$--$300$ ($281$ steps), and peak memory is the maximum allocated memory per device over this window. Forward-only overhead is the median time ratio over full held-out evaluation passes at two sequences per GPU ($100$ passes for iHC and $3$ for mHC).

\begin{table}[!htb]
\centering
\caption{\textbf{Measured overhead of GDHC ($s=5$) relative to its matched A700M base.} Times are percentage increases; memory is the additional peak allocated memory per device. Decoding ranges cover two profiled ranks.}
\label{tab:cost}
\small
\begin{tabular}{lcccc}
\toprule
\thd{Base} & \thd{Training step} & \thd{Peak memory} & \thd{Forward-only} & \thd{Decoding GPU time} \\
\midrule
iHC & $+1.6\%$ & $+0.08$ GB & $+1.5\%$ & $+0.14$--$0.19\%$ \\
mHC & $+2.8\%$ & $+0.12$ GB & $+5.4\%$ & $+1.9$--$2.2\%$ \\
\bottomrule
\end{tabular}
\end{table}

\textbf{Decoding.} The A700M decoding pairs use $94.0$B training tokens for iHC and $23.5$B for mHC. We serve each pair with SGLang~\citep{zheng2024sglang} on one eight-GPU node ($80$\,GB and one data-parallel rank per GPU) in bf16 with CUDA graphs. A single fused kernel computes the GDHC gates and each sub-layer's $4\times4$ transition, reading the state once and keeping the fp32 reductions in registers. On iHC, this kernel also replaces the construction of the identity transition; on mHC, it reads the existing Sinkhorn matrix and applies erasure to it as a rank-one update. We profile one request with a $512$-token input per rank (batch size $1$ per GPU, greedy decoding) and average the GPU time per decoding step over $56$ captured steps. On one rank, the base and GDHC times are $2012.5$ and $2015.4\,\mu$s for iHC and $1983.1$ and $2021.7\,\mu$s for mHC. Median time to first token is comparable within each pair, at $49$--$59$ ms across the tested settings ($1{,}024$-token prompts; $1$--$64$ concurrent requests). The retention heads add about $0.02\%$ to active parameters on A700M and $0.03\%$ on A500M and A1B. Appendix~\ref{app:repro} gives the totals including normalization gains for A500M and A1B. The attention KV cache is unchanged.

\subsection{Optimization, expert layers, and parameter counting}
\label{app:repro}
\textbf{Learning-rate schedule.} For A500M and A1B, the warmup-stable-decay schedule uses a $750$-step linear warmup to $10^{-3}$, followed by a constant phase that contains the A500M $50$K and A1B $50$K and $80$K checkpoints. Each base/variant pair uses the same schedule.

\Needspace{6\baselineskip}
\textbf{Optimizers.} Matrix parameters use Muon (momentum $0.95$, five quintic Newton--Schulz steps, extra scale $0.2$), with query/key/value and FFN projections orthogonalized per head or per block. AdamW ($\beta_1=0.9$, $\beta_2=0.95$, $\epsilon=10^{-15}$) covers the input embeddings, output head, router, learned position table, all biases and one-dimensional parameters, and all GDHC decay/erase projections, scales, and biases. Both groups use a peak learning rate of $10^{-3}$. Weight decay is $0.1$ for parameters with two or more dimensions, except biases and normalization weights, and zero otherwise. Gradients are clipped at global norm $1.0$.

\textbf{Expert layers.} Layer $0$ is a dense SwiGLU layer with hidden width $2048$; the remaining $L-1$ layers are MoE layers, $17$ for A500M and $29$ for A1B. Each MoE layer has $256$ routed experts with top-$5$ routing and one shared SwiGLU expert with dimensions $1024\to512\to1024$. Routed experts operate in a $512$-dimensional latent space, entered and left through two projections shared across experts ($1024\leftrightarrow512$). ``Expert width $512$'' in Table~\ref{tab:config} denotes the routed expert's SwiGLU hidden width in this latent space, so each expert has three $512\times512$ matrices.

\textbf{Parameter counting.} Total counts include every trainable parameter, including the untied input and output embeddings ($2\times201{,}216\times1024$). Active counts exclude the input-embedding table, which is a lookup, and include only the five selected routed experts per layer: $P_{\mathrm{active}}=P_{\mathrm{total}}-P_{\mathrm{input\ embedding}}-\tfrac{251}{256}P_{\mathrm{routed\ experts}}$. Table~\ref{tab:params} lists the rounded counts of the iHC checkpoints. GDHC adds one erase head per sub-layer and a decay head every fifth sub-layer, each with $nC=4096$ projection weights, one scale, and one bias. This gives $44$ heads ($180{,}312$ parameters) on A500M and $72$ heads ($295{,}056$ parameters) on A1B, on either base. These counts cover the heads alone. Per-stream normalization adds $2LnC$ learned gain parameters, bringing the total increment over a base without these gains to $327{,}768$ parameters on A500M and $540{,}816$ on A1B (about $0.06\%$ of active parameters in each case).

\begin{table}[H]
\centering
\caption{\textbf{Parameter counts of the iHC checkpoints.} Rounded counts in billions.}
\label{tab:params}
\small
\begin{tabular}{lrr}
\toprule
\thd{Component} & \thd{A500M} & \thd{A1B} \\
\midrule
Routed experts & $3.42$ & $5.84$ \\
Attention & $0.21$ & $0.49$ \\
Output head & $0.21$ & $0.21$ \\
Input embedding & $0.21$ & $0.21$ \\
Shared experts & $0.027$ & $0.046$ \\
Latent projections & $0.018$ & $0.030$ \\
Routers & $0.009$ & $0.015$ \\
Dense layer & $0.006$ & $0.006$ \\
Other & $0.003$ & $0.002$ \\
\midrule
Total & $4.11$ & $6.84$ \\
Active & $0.547$ & $0.907$ \\
\bottomrule
\end{tabular}
\end{table}

\subsection{Limitations}
\label{app:limits}
The A500M and A1B performance comparisons cover $0.55$B and $0.91$B active parameters and up to $83.89$B training tokens; the independent-seed repeat uses a separate $0.71$B-active model at $23.5$B tokens. The main remaining step is validation at larger model and data scales to test whether the benefits persist with greater capacity and longer training.

Sensitivity to stream width remains untested, and broader sensitivity to decay placement beyond the dense and $s=5$ settings remains to be quantified. The fixed common-mode key gives preliminary evidence for write alignment; a coupled erase/write gate and other matched retention parameterizations would help distinguish the roles of the tied key and the added transition flexibility. The DDL comparison covers DDL-TC without EC at two convolution widths and one training budget; its CC and EC variants are not evaluated.

\end{document}